\documentclass{article} %
\usepackage{iclr2027_conference,times}

\usepackage{amsmath,amsfonts,bm}

\def\eqref#1{equation~\ref{#1}}

\def\1{\bm{1}}

\DeclareMathAlphabet{\mathsfit}{\encodingdefault}{\sfdefault}{m}{sl}
\SetMathAlphabet{\mathsfit}{bold}{\encodingdefault}{\sfdefault}{bx}{n}

\providecommand{\sysname}{\textsc{CooperTrace}\xspace}
\newif\ifshowrev
\showrevfalse

\definecolor{goodgreen}{RGB}{204,255,204}
\definecolor{mediumyellow}{RGB}{255,255,204}
\definecolor{badred}{RGB}{255,204,204}

\usepackage[utf8]{inputenc} %
\usepackage[T1]{fontenc}    %
\usepackage{url}            %
\usepackage{booktabs}       %
\usepackage{amsfonts}       %
\usepackage{nicefrac}       %
\usepackage{microtype}      %
\usepackage{xcolor}         %
\usepackage{wrapfig}
\usepackage{xspace}
\usepackage{subcaption}

\usepackage{booktabs,multirow,xcolor,colortbl}
\usepackage{multirow}
\usepackage{xcolor}
\usepackage{colortbl}
\usepackage[normalem]{ulem}
\usepackage{balance}
\usepackage{siunitx}
\usepackage{float}   %
\usepackage{placeins}
\usepackage{caption}
\usepackage{makecell}
\usepackage{array}

\providecommand\paraspace{\vspace*{0.5ex}}
\providecommand\parab[1]{\paraspace\noindent\textbf{#1}}

\newcommand{\eg}{\textit{e.g.,}\xspace}

\usepackage{amssymb}
\usepackage{booktabs}
\usepackage{multirow}
\usepackage{array}
\usepackage{graphicx}
\usepackage{xcolor}
\usepackage{comment}
\usepackage{natbib}
\usepackage{placeins}
\usepackage{url}
\usepackage{hyperref}
\usepackage{enumitem} 
\hypersetup{colorlinks=true,linkcolor=blue!60!black,citecolor=blue!60!black,urlcolor=blue!60!black}

\includecomment{outlinenotes}   %
\newif\ifdraftnotes
\draftnotestrue                 %

\newcommand{\na}{--}
\newcommand{\shrinkfit}[1]{\resizebox{\ifdim\width>\linewidth\linewidth\else\width\fi}{!}{#1}} %

\newcommand{\minade}{minADE}
\newcommand{\minfde}{minFDE}
\newcommand{\yes}{$\checkmark$}
\newcommand{\no}{$\times$}
\newcolumntype{P}[1]{>{\raggedright\arraybackslash}p{#1}}

\title{CooperTrace: Cooperative Multi-Modal\\ End-to-End Motion Prediction\\ via V2X Communication
}

\newif\ifarxiv
\arxivtrue
\ifarxiv
\author{Bo Wu$^{1}$, Dylan Wong$^{1}$, Jerry Li$^{2}$, Jiachen Li$^{3\ddagger}$, Hang Qiu$^{1\ddagger}$ \\ {\small $^{1}$University of California, Riverside \enspace $^{2}$University of Southern California \enspace $^{3}$Georgia Institute of Technology} \\ {\small\texttt{\{bwu109, dwong133, hangq\}@ucr.edu, lijc@usc.edu, jiachen\_li@gatech.edu}} \\ {\small $^{\ddagger}$Corresponding authors}}
\else
\author{Anonymous authors \\ Paper under double-blind review}
\fi

\ifarxiv\iclrfinalcopy\fi %
\begin{document}

\maketitle
\ifarxiv\vspace{-22pt}\fi %

\begin{abstract}
Modern autonomous driving stacks transition from modular pipelines to end-to-end learning frameworks. Equipped with diverse sensing modalities, autonomous vehicles are increasingly robust to sensor degradation and long-tail events. In the meantime, leveraging Vehicle-to-everything (V2X) communication, recent cooperative autonomy research also expands from perception to downstream tasks, demonstrating the benefits of situational awareness beyond individual sensing range. However, it is unclear how multi-modal sensing would interact with the end-to-end learning paradigm in the V2X setting.
In this paper, we present \sysname, a \textit{cooperative, multi-modal, and end-to-end} motion prediction framework to explore the feasibility and efficacy of this three-fold combination. 
\sysname fuses LiDAR and camera at every agent, attends to the features of connected agents, and trains the forecaster on explicit tracker-generated cooperative histories. Under a unified protocol that counts the agents each method misses, we find that recent query-centric cooperative systems lose accuracy by discarding explicit coordinates and training without realistic tracker noise.
Extensive evaluations on both simulated and real-world cooperative datasets show that \sysname achieves up to 67\% lower \minade@5s and 173\% higher MOTA than the state-of-the-art methods.
We further evaluate its cooperative gains under emulated sensor degradation, applied to simulated and real-world sensor data, partner delays, and compressed communication. \sysname's multi-modal multi-agent fusion maintains stable performance across these settings and degrades gracefully when one modality becomes unavailable, and its features can be compressed from 18\,MB to 13.5\,KB per partner per frame at a cost of only 1.5 points of detection mAP$_{\mathrm{BEV}}$. The project page is at \url{https://cisl.ucr.edu/CooperTrace}.
\end{abstract}

\section{Introduction}
\label{sec:intro}

\begin{wraptable}{r}{0.55\linewidth}
\vspace{-4mm}
\caption{Comparison across cooperative and end-to-end driving models. $K$ is the number of forecast modes.}
\label{tab:novelty}
\vspace{-2mm}
\centering
\resizebox{\linewidth}{!}{
\begin{tabular}{lccccc}
\toprule
Method & V2X & Multi-modal & E2E & Track & Forecast \\
\midrule
FaF   & \no  & \no    & \yes & \yes & \yes \\
UniAD         & \no  & \no   & \yes & \yes & \yes \\
FusionAD      & \no  & \yes  & \yes & \yes & \yes \\
CMP           & \yes & \no    & \no  & \yes & \yes \\
V2XPnP        & \yes & \no    & \no  & \no  & $K{=}1$ \\
UniV2X        & \yes & \no    & \yes & \yes & \yes \\
UniMM-V2X     & \yes & \no    & \yes & \yes & \yes \\
CoopTrack     & \yes & \no    & \yes & \yes & \no \\
\midrule
\textbf{\sysname (Ours)} & \yes & \yes & \yes & \yes & $K{=}6$ \\
\bottomrule
\end{tabular}
}
\vspace{-4mm}
\end{wraptable}

To navigate complex and dynamic environments safely, autonomous vehicles require precise motion forecasting to predict the future trajectories of surrounding agents. Yet the observations available to the forecaster are often incomplete or unreliable. Occlusions and limited sensing range restrict what a single vehicle can observe, while individual sensors may degrade under adverse conditions. V2X cooperation and multi-modal fusion address these issues in complementary ways. Cooperation provides observations from additional viewpoints, while multi-modal sensing provides complementary information from different sensor modalities. However, even when these additional observations can improve perception, errors in perception and tracking may still propagate into downstream forecasting in modular pipelines, motivating end-to-end optimization of these stages. Existing end-to-end motion forecasting methods exploit V2X cooperation and multi-modal sensing separately. Multi-modal approaches remain single-agent~\citep{ye2023fusionad}, while cooperative end-to-end approaches remain single-modality~\citep{yu2025univ2x,song2026unimm}. Thus, as summarized in Table~\ref{tab:novelty}, their integration within an end-to-end motion forecasting framework remains unexplored.\looseness=-1 %

\setlength{\textfloatsep}{20pt}
\begin{figure}[t]
\centering
\includegraphics[width=\textwidth]{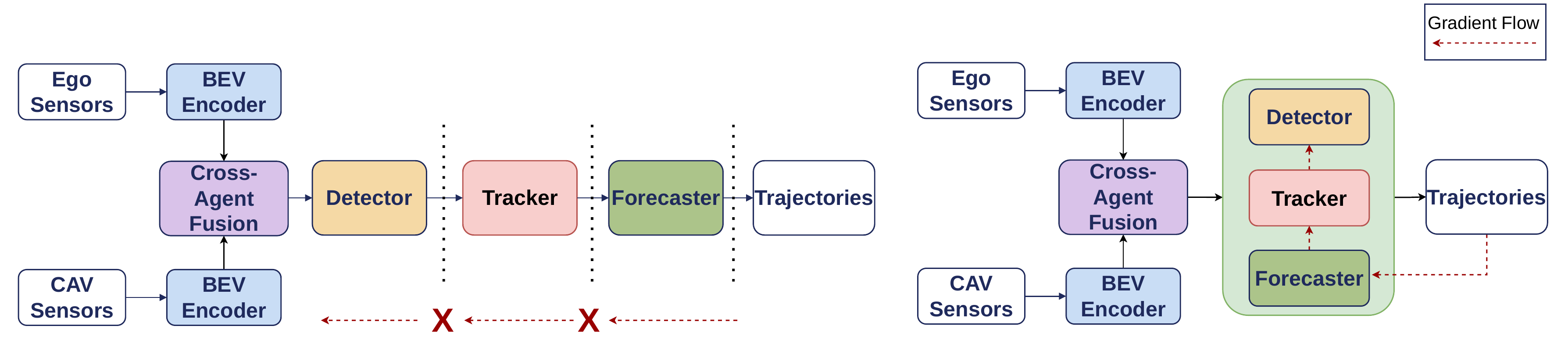}
\caption{Example illustration of modular (\eg CMP~\citep{wang2025cmp}) and end-to-end (\eg UniV2X~\citep{yu2025univ2x}, UniMM-V2X~\citep{song2026unimm}) cooperative pipelines. Left: A modular cooperative pipeline passes boxes between detector, tracker, and forecaster, so no gradients are back-propagated. Right: single end-to-end graph from multi-agent input to trajectories.}

\label{fig:teaser}
\vspace{0mm}
\end{figure}

Furthermore, even with cooperative and multi-modal observations fused end-to-end, the forecaster still depends on a history produced by its own tracker, and that history carries coasted frames, localization drift and fragmented identities. Existing end-to-end systems keep no explicit trajectory. The history lives implicitly inside the track query, shaped by an auxiliary loss that is supervised by annotation, so the forecaster never sees the positions the tracker actually produced and the query can only be taught the annotated past. Modular pipelines do pass an explicit trajectory, but train the forecaster only on the tracks their tracker completes. In neither case does the forecaster learn from the histories it will actually receive in deployment.

Also, robust multi-modal forecasting requires that each sensing modality remain useful when another becomes unreliable. If the camera branch depends on LiDAR-derived inputs or features at inference, degradation of the LiDAR sensor can also impair camera-based predictions, reducing the redundancy provided by multi-modal sensing. 

Motivated by these challenges, we introduce \sysname, an end-to-end cooperative motion forecasting framework that integrates both V2X cooperation and LiDAR-camera fusion. \sysname unifies detection, tracking, and forecasting within a differentiable framework and trains the forecaster on tracker-generated histories to match deployment conditions. To preserve cross-modal redundancy, LiDAR is used to supervise camera depth estimation during training time but is not required by the camera branch at inference. Figure~\ref{fig:teaser} contrasts an illustrative modular cooperative perception--tracking--forecasting pipeline with an end-to-end pipeline, which maintains a differentiable path from cooperative multi-modal observations to tracked representations and trajectory forecasts.

Our contributions are summarized as follows: %
\begin{itemize}[leftmargin=*, topsep=2pt, itemsep=1pt, parsep=0pt]
    \item \textbf{Cooperative multi-modal E2E forecasting.} To our knowledge, \sysname is the first framework to integrate V2X cooperation and LiDAR-camera fusion into one differentiable perception-tracking-forecasting graph with an explicit history produced by its own tracker.
    \item \textbf{Training on tracker-generated cooperative histories.} In addition to propagated track queries, \sysname feeds an explicit one-second cooperative tracking history into the motion prediction head through a learned gate, and trains the forecaster on the histories that its own tracker produces.
    \item \textbf{Modality independence and robustness.} \sysname exploits projected LiDAR as depth supervision for the camera only during training time to enhance sensor fusion, but keeps the camera branch independent at inference time to minimize the impact of sensor degradation.
    \item \textbf{A unified evaluation protocol.} We re-evaluate CMP~\citep{wang2025cmp} and UniV2X~\citep{yu2025univ2x} on all three datasets with a single scorer, which reports the displacement error on the agents each method covers and charges it for missed agents and false tracks through coverage and EPA.\looseness=-1
\end{itemize}

We evaluate \sysname on both simulated (OPV2V~\citep{xu2022opv2v}) and real-world (V2X-Seq~\citep{yu2023v2xseq} and CooperScene~\citep{wu2026cooperscene}) datasets under this unified protocol (Section~\ref{sec:setup}).
Compared to CMP~\citep{wang2025cmp} and UniV2X~\citep{yu2025univ2x}, \sysname reduces \minade@5s by 25\% and 61\% on OPV2V. On V2X-Seq, it reduces \minade@5s by 46\% and 67\%. On CooperScene, \sysname forecasts more than three times as many vehicles as CMP (coverage 0.723 vs.\ 0.219) and attains a higher EPA (0.490 vs.\ 0.185). Across all three datasets, \sysname achieves 110\% higher mean forecasting coverage than CMP and 165\% higher than UniV2X. Ablations on OPV2V support the two design choices. Training the forecaster on tracker-generated histories, instead of histories completed with ground truth, lowers \minade@5s from 2.01\,m to 1.78\,m, and under LiDAR beam reduction at moderate severity the camera branch raises the forecasting coverage of the cooperative model from 32.7\,\% to 63.1\,\%.

\section{Related work}
\label{sec:related}

\parab{Cooperative and end-to-end autonomy.}
Cooperative methods extend sensing through shared representations, including bird's-eye-view (BEV) fusion~\citep{wang2020v2vnet,xu2022v2xvit,xu2022cobevt}, communication-efficient fusion~\citep{hu2022where2comm}, and pose-robust fusion~\citep{lu2023coalign}. In parallel, end-to-end systems jointly learn perception, tracking, and prediction from single-agent LiDAR~\citep{luo2018faf,liang2020pnpnet}, cameras~\citep{gu2023vip3d,hu2023uniad}, or LiDAR-camera fusion~\citep{ye2023fusionad}. Recent work combines these directions. CMP~\citep{wang2025cmp} forecasts from cooperative detections through a non-differentiable Kalman-filter tracker~\citep{weng2020ab3dmot}. V2XPnP~\citep{zhou2025v2xpnp} uses staged LiDAR fusion for single-trajectory prediction without a tracker. UniV2X~\citep{yu2025univ2x} and UniMM-V2X~\citep{song2026unimm} jointly model cooperative camera perception and prediction. CoopTrack~\citep{zhong2025cooptrack} extends end-to-end cooperation to tracking without forecasting. Cooperative forecasting has also been studied with ground-truth tracks, as in V2X-Graph~\citep{ruan2024v2xgraph} and Co-MTP~\citep{zhang2025comtp}, so their forecasters receive cleaner track histories than a deployed tracker would provide. 
Explicit trajectory histories are standard in motion forecasting~\citep{gao2020vectornet,shi2022mtr}, and PnPNet~\citep{liang2020pnpnet} trains its forecaster on the output of its own tracker. To our knowledge, \sysname is the first framework to integrate V2X cooperation and LiDAR-camera fusion in an end-to-end perception-tracking-forecasting pipeline whose forecaster combines the propagated track queries with the explicit histories of its own tracker through a learned gate.\looseness=-1

\parab{Multi-modal fusion and sensor degradation.} LiDAR and camera exhibit complementary failure modes. LiDAR degrades with range and adverse weather, whereas cameras retain dense appearance cues but require depth estimation. BEVFusion~\citep{liu2023bevfusion} fuses both modalities in BEV space, TransFusion~\citep{bai2022transfusion} combines them in a query-based detector, and FusionAD~\citep{ye2023fusionad} extends LiDAR-camera fusion to end-to-end prediction. Camera features are lifted to BEV with a predicted depth distribution~\citep{philion2020lift}, which can be supervised by projected LiDAR during training~\citep{li2023bevdepth} so that the camera branch needs no LiDAR input at inference. Robustness to sensor degradation has primarily been studied at the detection level under corruptions such as adverse weather, LiDAR sparsification, camera degradation, and sensor misalignment~\citep{beemelmanns2024multicorrupt}. We instead study whether these effects persist through perception, tracking, and forecasting, and whether cross-agent and cross-modal redundancy complement or substitute for one another (Section~\ref{sec:robust}).

\section{Method}
\label{sec:method}

\subsection{Overview}
\label{sec:overview}
\begin{figure}
\centering
\includegraphics[width=\textwidth]{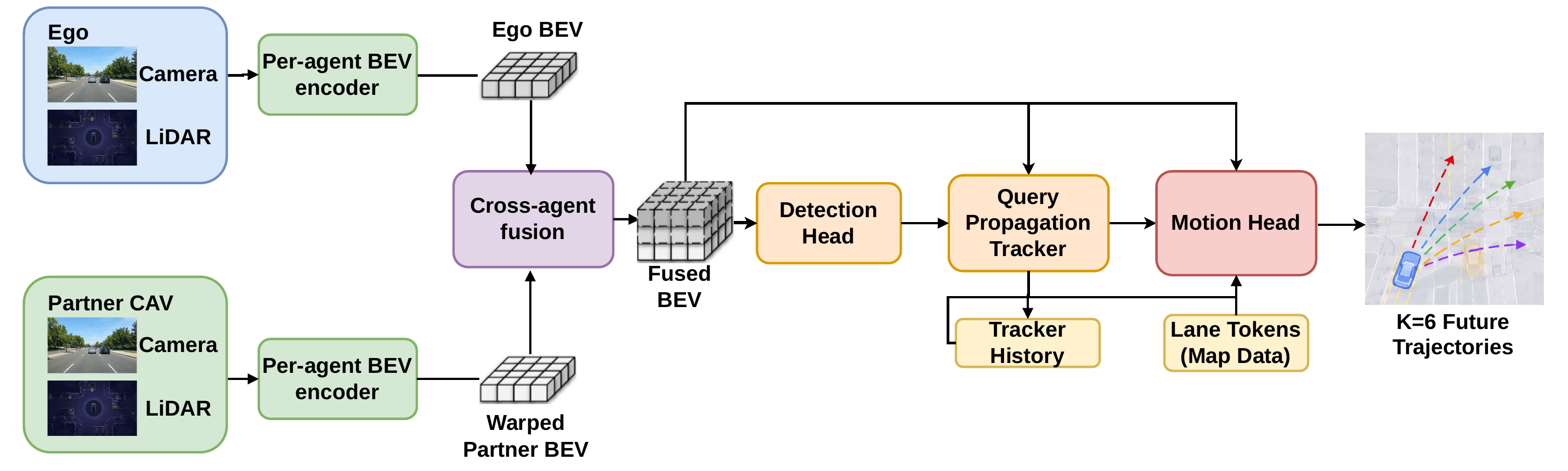}
\caption{\sysname Overview. Per-agent LiDAR-camera BEVs are fused across agents in the ego frame. Detection queries propagate across frames as track queries, and the motion head decodes $K{=}6$ futures from each query, its tracker-generated history and the fused BEV with lane tokens.}
\label{fig:arch}
\end{figure}

\sysname is a cooperative multi-modal end-to-end motion prediction framework, which maps the raw sensor streams of several connected vehicles to future trajectories inside one differentiable graph. Figure~\ref{fig:arch} shows an overview of \sysname. Each agent encodes its LiDAR and camera data into BEV representations. Partner BEVs are warped into the ego frame and fused by cross-agent attention, so information from different agents and modalities meets in one tensor. Object queries decoded from the fused BEV are carried to the next frame as track queries without detachment, which allows the forecasting loss to reach the upstream features. The motion head learns from a combination of BEV features, track queries, and cooperative tracking histories.

We consider an ego vehicle and up to $N_{\max}-1$ connected partners within communication range. Each agent observes its surroundings with LiDAR and cameras at 10\,Hz and knows its pose in the world frame. Each partner encodes its observations on board and transmits only the resulting BEV feature map and its pose to the ego vehicle (Section~\ref{sec:coop}). From its own observations and the received features, the ego vehicle detects and tracks the surrounding vehicles and forecasts their motion. For each tracked vehicle it predicts $K=6$ future trajectories over 5\,s, 50 steps at 10\,Hz. At deployment, the history read by the forecaster comes from the system's own tracks, never from annotations. The resulting coverage-aware protocol is given in Section~\ref{sec:setup}.

In the following subsections, we describe the perception (Section~\ref{sec:coop}), tracking (Section~\ref{sec:track}), and forecasting (Section~\ref{sec:motion}) modules, followed by the training procedure (Section~\ref{sec:training}).

\subsection{Cooperative multi-modal perception}
\label{sec:coop}

Each agent encodes its own sensors in its local BEV frame. LiDAR goes through voxelization, a 3D sparse encoder and a 2D BEV backbone. Images go through a Swin backbone and are lifted to BEV in the lift-splat form used by BEVFusion~\citep{liu2023bevfusion}. A convolutional fuser combines the two into one BEV map $\mathbf{B}_i$. Every partner transmits its BEV feature to the ego vehicle, where it is warped into the ego frame with the relative pose, and the ego and warped partner maps are stacked along an agent axis. Alternating local-window and global attention then exchanges information across agents,
$$
\mathbf{F}
=
\operatorname{Fuse}
\left(
\mathbf{B}_0,\,
\mathcal{W}_{1\rightarrow 0}(\mathbf{B}_1),\,
\ldots,\,
\mathcal{W}_{N\rightarrow 0}(\mathbf{B}_N)
\right),
$$
where $\mathbf{B}_0$ is the ego feature and $\mathcal{W}_{i\rightarrow 0}$ the warp of partner $i$ into the ego frame. Only the BEV map and the pose are exchanged between agents. Section~\ref{sec:comm} and Appendix~\ref{app:txladder} report the payload and its compression. A TransFusion~\citep{bai2022transfusion} head with 200 object queries of dimension 128 decodes detections from $\mathbf{F}$ and is trained with the detection loss $\mathcal{L}_{\mathrm{det}}$.

\paragraph{Camera depth.} The value of a second modality depends on whether it remains functional when the primary one degrades. Some multi-modal detectors inject projected LiDAR depth into the camera pathway, creating an inference-time dependence between the branches. In contrast, BEVDepth-style methods~\citep{li2023bevdepth} use projected LiDAR only to supervise camera depth during training. We adopt this formulation within a fused detector. LiDAR provides a training target for the camera depth distribution but is not an inference-time input, which makes the camera branch structurally independent of LiDAR. Section~\ref{sec:robust} evaluates the benefit of this independence under LiDAR degradation.

\subsection{Query-propagation tracking}
\label{sec:track}

Detection queries enter a track-query decoder $\mathrm{Dec}$, whose layers apply self-attention among the queries, cross-attention to the fused BEV $\mathbf{F}_t$ of frame $t$, and a feed-forward network. Queries matched to an object become track queries $\mathbf{q}^{\mathrm{trk}}$ and are carried to the next frame as
\[
\mathbf{q}^{\mathrm{trk}}_{t} = \mathrm{Dec}(\mathbf{q}^{\mathrm{trk}}_{t-1}, \mathbf{F}_t).
\]
The track queries are not detached between frames, so gradients propagate across the frames of a clip. During training, each track query is assigned to one ground-truth object and keeps this assignment in every frame of the clip, and the tracking loss is\looseness=-1
\[
\mathcal{L}_{\mathrm{trk}} = \mathcal{L}_{\mathrm{center}} + \mathcal{L}_{\mathrm{exist}},
\]
where $\mathcal{L}_{\mathrm{center}}$ is the $L_1$ error between the center a track query regresses and the center of its assigned ground-truth object, and $\mathcal{L}_{\mathrm{exist}}$ is a binary cross-entropy on each query's existence score. At inference, each propagated track query predicts the current center of its vehicle and is matched to the nearest box of the detection head if that box lies within 2\,m of the predicted center. Unmatched boxes start new tracks, and a track without a matched box is kept for at most three frames. The tracker determines the input of the forecaster, namely which vehicles receive a history and how noisy that history is. Appendix~\ref{app:track} compares this tracker with a modular tracker in history noise and identity switches (Table~\ref{tab:abl-tracker}).

\subsection{Motion forecasting}
\label{sec:motion}

For every track the motion head decodes $K=6$ trajectories of 50 steps at 10\,Hz and a probability for each. Existing query-based end-to-end systems pass the track query and the current box to the forecaster and integrate the history into the query, while modular pipelines pass a trajectory only. \sysname passes both. The query connects the forecasting loss to detection and fusion, and the explicit history provides the kinematics that the query lacks. Before decoding, every input is rotated into the track's own heading frame, with the vehicle's current direction of travel along the $x$-axis, which makes the inputs invariant to the heading of the vehicle. The decoded trajectories are rotated back into the ego frame afterwards. The head has four inputs, namely the history and the query of the track, the fused BEV, and the lanes.

\begin{itemize}[leftmargin=*, topsep=2pt, itemsep=1pt, parsep=0pt]
\item \textbf{Tracker-generated history.} The last 11 tracker positions are differenced into ten displacements, clamped at 3\,m per step to bound the effect of a tracker outlier, and encoded with a GRU into $\mathbf{h}$. During training these histories come from the deployed tracker rather than from annotations.
\item \textbf{Track query.} The propagated query $\mathbf{q}^{\mathrm{trk}}_{t}$ is added to the history encoding $\mathbf{h}$ through a learned per-agent gate, $\mathbf{c} = \mathrm{ReLU}(\mathbf{W}_h\mathbf{h} + g\,\mathbf{W}_q\mathbf{q}^{\mathrm{trk}}_{t} + \mathbf{b})$ with $g=\sigma(\mathbf{w}^\top[\mathbf{h};\mathbf{q}^{\mathrm{trk}}_{t}]+b_g)$, and the query is dropped for a random 30\,\% of the tracks during training (Table~\ref{tab:abl-hist}).
\item \textbf{Scene context.} Mode queries cross-attend to the fused BEV $\mathbf{F}_t$ around the current track position, with learned encodings of the sampled coordinates.
\item \textbf{Lane context.} When a map is available, the eight nearest lane centerlines are encoded pointwise as polylines by a shared MLP and attended to by the mode queries. Missing lane sets are fully masked, so the same head runs on map-free datasets. Table~\ref{tab:abl-axes} ablates this input and Appendix~\ref{app:ablation} compares polylines with the BEV lane raster used by CMP.
\end{itemize}

Each mode starts from a learned anchor embedding, and the anchor trajectories are obtained by $k$-means over training futures. Let $\hat{\boldsymbol{\tau}}_{k} \in
  \mathbb{R}^{50\times 2}$ be the trajectory decoded for mode $k$, $p \in \mathbb{R}^{K}$ the predicted mode probabilities, and $\boldsymbol{\tau}^{*}$ the ground-truth future of
  the track. The objective is the standard winner-takes-all loss over the $K$ modes,
  \begin{equation}
  \label{eq:motloss}
  \mathcal{L}_{\mathrm{mot}}
  = \big\| \hat{\boldsymbol{\tau}}_{k^{*}} - \boldsymbol{\tau}^{*} \big\|_{\text{smooth-}L_1}
  + \tfrac{1}{2}\,\mathrm{CE}(p, k^{*})
  + \lambda\,\mathcal{L}_{\mathrm{lane}},
  \qquad
  k^{*} = \arg\min_{k} \big\| \hat{\boldsymbol{\tau}}_{k} - \boldsymbol{\tau}^{*} \big\|,
  \end{equation}
  where $k^{*}$ is the mode closest to the ground truth. Only this mode is regressed, the cross-entropy term trains $p$ to select it, and $\mathcal{L}_{\mathrm{lane}}$ penalizes its distance to
  the nearest lane when a map is available ($\lambda=0.5$, $\lambda=0$ on map-free datasets).

\parab{Coverage.} A trajectory is produced only for tracks confirmed by at least three detections, matched within the last three frames, and holding a complete history of 11 positions (1\,s at 10\,Hz). A vehicle that the tracker drops receives no forecast. We therefore report \emph{coverage}, the fraction of eligible vehicles that receive a forecast, together with every error metric.

\subsection{Training}
\label{sec:training}

\parab{Stages.} Training proceeds in four stages. The detector is trained first, then the tracker with the detector frozen, and then the motion head with the tracker frozen. A final joint stage fine-tunes all modules above the frozen per-agent trunk with one backward pass per clip, under
\begin{equation}
\label{eq:loss}
\mathcal{L} = \mathcal{L}_{\mathrm{det}} + \mathcal{L}_{\mathrm{trk}} + \mathcal{L}_{\mathrm{mot}},
\end{equation}
with $\mathcal{L}_{\mathrm{mot}}$ from Equation~\ref{eq:motloss} and learning-rate multipliers of 0.05 for the fusion blocks and detection head and 0.1 for the tracker. The stages share one differentiable graph. No module passes decoded boxes to the next, and the forecasting loss alone produces gradients in the fusion module and the detection head, within a frame and across frames (Appendix~\ref{app:grad}). At deployment, forecasting histories contain the drift, coasting, and fragmentation produced by the tracker. We therefore train the motion head on tracker-generated histories rather than annotations, using ground truth only to associate each history with its future target. Section~\ref{sec:ablation} compares alternative history sources. In the joint stage, the current position of each history is the box center predicted by the tracker being fine-tuned, which carries gradient, and the ground-truth future is expressed relative to it. The ten earlier positions come from histories cached before the joint stage. With histories cached before the joint stage and anchored at ground-truth positions, joint fine-tuning brings a smaller gain (Table~\ref{tab:abl-axes}).\looseness=-1

\parab{Initialization.} On OPV2V and CooperScene, the LiDAR + camera model is initialized from the trained LiDAR model. The LiDAR trunk and the detection head are frozen and the camera fuser is initialized to zero, so training starts from the output of the LiDAR model. On V2X-Seq, the LiDAR + camera model is trained without this initialization.
During joint training the 7.4\,M-parameter per-agent trunk stays frozen and everything above it is trained. The memory budget behind this choice is in Appendix~\ref{app:grad}.
\section{Experiments}
\label{sec:exp}
\subsection{Setup}
\label{sec:setup}
\parab{Datasets.}
We evaluate motion prediction on three cooperative datasets: OPV2V~\citep{xu2022opv2v}, CooperScene~\citep{wu2026cooperscene}, and V2X-Seq~\citep{yu2023v2xseq}, spanning simulated and real-world settings. We use three cooperating agents by default where supported and five in the scaling ablation. V2X-Seq uses its native vehicle--infrastructure pair. 

\parab{Baselines.}
For motion prediction, the baselines include CMP~\citep{wang2025cmp} and UniV2X~\citep{yu2025univ2x}.
For detection, we compare with 
CoBEVT~\citep{xu2022cobevt},
ERMVP~\citep{zhang2024ermvp}, 
and CoSDH~\citep{xu2025cosdh}. Additional datasets and baselines are reported in Appendix~\ref{app:det}.

\parab{Metrics.}
We score every method against one ground truth, the union of all agent labels within the ego vehicle's detection range. A prediction is eligible when its ground-truth box exists and a complete 5\,s future is available. Scoring further requires at least three tracker detections and a match within the last three frames.

For motion prediction, we report \emph{minADE} and \emph{minFDE} at 1, 3, and 5\,s with $K{=}6$, together with \emph{coverage} and \emph{EPA}~\citep{gu2023vip3d}. Coverage is the fraction of eligible
agents that receive a forecast. Following ViP3D, EPA penalizes false
positive forecasts and is computed over the eligible population as
$(N_{\mathrm{hit}}-0.5N_{\mathrm{FP}})/N_{\mathrm{eligible}}$.
 Predicted and ground-truth agents are matched using a 2\,m center-distance threshold at the current frame. A matched prediction is counted as a hit if its minimum final displacement error at 5\,s is within 2\,m, while unmatched forecast tracks are counted as false positives.
 For tracking, we follow the AB3DMOT~\citep{weng2020ab3dmot} protocol and CLEAR-MOT~\citep{bernardin2008evaluating}, using a 2\,m center-distance gate consistent with the forecaster's position-based input. For detection, we report AP$_{\mathrm{BEV}}$ and AP$_{\mathrm{3D}}$ at IoU thresholds of 0.3, 0.5, and 0.7. Detection ranges are listed in Appendix~\ref{app:det}.

\enlargethispage{6pt}%
\parab{Unified protocol.}
Published cooperative-prediction results are not directly comparable because their evaluation protocols differ. CMP filters detections with ground truth before tracking, which removes false detections and identity errors. The published \minade\ of UniV2X (0.69\,m) comes from the EPA table of its evaluator, whose standard table gives 2.86\,m for the same run.
We therefore re-evaluate all baselines under a unified protocol and validate each conversion against published results (Appendix~\ref{app:protocol}). Under this protocol, a single scorer reports \minade{} and \minfde{} on the agents that each method covers, and coverage and EPA charge every method for missed agents and false tracks over the same eligible set. The CMP rows retain the ground-truth filtering of its pipeline, on which its forecaster is trained, which favors CMP in the false-positive term of EPA. UniV2X is scored at its native 2\,Hz, and the comparison on V2X-Seq uses the agents and timestamps that both methods cover (Table~\ref{tab:common-set}).\looseness=-1

\subsection{End-to-end results}
\label{sec:main}

\parab{Motion prediction.}
Table~\ref{tab:motion} compares the three cooperative motion prediction systems. On OPV2V, \sysname reduces \minade@5s by 25\,\% relative to CMP while forecasting 18 percentage points more of the eligible population (coverage 0.893 vs.\ 0.711). On V2X-Seq, it reduces \minade@5s by 67\,\% relative to UniV2X at 2.5$\times$ higher coverage. On the agents and 2\,Hz timestamps that both methods forecast, the reduction is 65\,\% (\minade@5s 2.953 vs.\ 1.045\,m, Appendix~\ref{app:external}), and it stays above 40\,\% with \sysname retrained at 2\,Hz, so the gap does not come from the frame rate. Against CMP, \sysname lowers \minade@5s by 46\,\% at 3.6$\times$ its coverage. On CooperScene, CMP attains a lower \minade\ but covers only 22\,\% of the eligible agents, against 72\,\% for \sysname, and its error is higher on the agents that it shares with the single-agent LiDAR model of \sysname (Appendix~\ref{app:samepop}). The EPA, which charges missed agents, is 0.490 for \sysname and 0.185 for CMP. CMP is evaluated with its released checkpoint on OPV2V and is retrained on CooperScene and V2X-Seq. UniV2X is evaluated with its released checkpoint on V2X-Seq and is retrained with its official four-stage pipeline on OPV2V and CooperScene (Appendix~\ref{app:external}). UniV2X forecasts at 2\,Hz, so its \minfde{} is read at the same horizons as that of \sysname, whereas its \minade{} averages the 2\,Hz steps instead of the 10\,Hz steps. Its endpoint errors are therefore directly comparable, and its averaged errors only on the common timestamps (Table~\ref{tab:common-set}).

\begin{figure}[t]
\centering
\includegraphics[width=\linewidth]{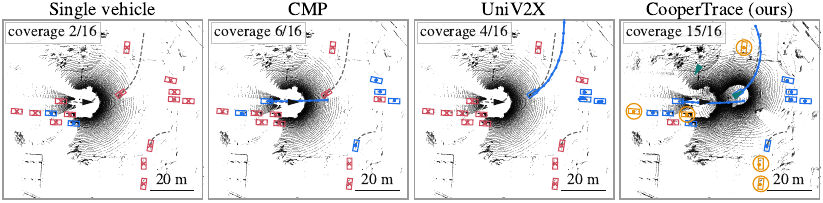}\\[4mm]
\includegraphics[width=\linewidth]{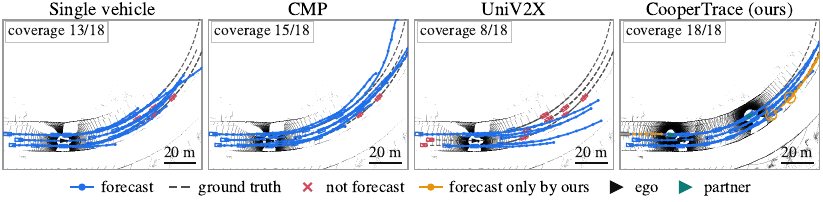}
\vspace{2mm}
\caption{Forecasts on a CooperScene intersection (top) and on an OPV2V curve (bottom).}
\label{fig:qual}
\vspace{2mm}
\end{figure}

\parab{Effect of cooperation.} Cooperation mainly improves coverage, because the agents that a partner adds are mostly occluded or distant (median 61\,m from the ego, Appendix~\ref{app:samepop}), and an agent dropped by the tracker receives no forecast. \sysname improves coverage on all three datasets, from 0.878 to 0.911 on OPV2V, 0.509 to 0.771 on CooperScene, and 0.626 to 0.793 on V2X-Seq (Table~\ref{tab:single-coop}), where the roadside partner also raises detection by 11 mAP$_{\mathrm{BEV}}$ points (Table~\ref{tab:detall}). Figure~\ref{fig:qual} shows a typical case on an OPV2V curve. The single vehicle and UniV2X miss the vehicles further along the bend, CMP covers most of them, but several of its forecasts leave the road, and \sysname forecasts all 18 eligible vehicles along the curve.

\parab{Tracking.}
\label{sec:tracking}
Cooperation improves tracking on every dataset, and tracking bounds forecasting coverage because an agent that the tracker drops is never forecast. Under the 2\,m center gate, \sysname reaches a MOTA of 81.9 on OPV2V, 57.9 on CooperScene and 62.1 on V2X-Seq (Table~\ref{tab:track-transfer}). CoBEVT with AB3DMOT, the tracker of CMP, reaches 21.2 on CooperScene, and UniV2X reaches 6.4 on the frames that it reports. Under the AB3DMOT protocol on OPV2V, \sysname reaches an sAMOTA of 0.675 against 0.649 for CoBEVT with AB3DMOT. Compared with a modular tracker on the same detections, the query-propagation tracker gives the forecaster histories with one third of the noise and 3.4 to 3.8 times fewer identity switches per matched frame (Table~\ref{tab:abl-tracker}).

\begin{table}
\caption{Cooperative motion prediction results (\sysname after joint fine-tuning).}
\label{tab:motion}
\vspace{-1mm}
\centering
\footnotesize
\renewcommand{\arraystretch}{1.05}
\setlength{\tabcolsep}{3.5pt}
\resizebox{\linewidth}{!}{%
\begin{tabular}{llccc|ccc|cc}
\toprule
& &  \multicolumn{3}{c|}{\minade$\downarrow$} & \multicolumn{3}{c|}{\minfde$\downarrow$} & & \\
Dataset & Method & @1s & @3s & @5s & @1s & @3s & @5s & Cov.$\uparrow$ & EPA$\uparrow$ \\
\midrule

\multirow{3}{*}{OPV2V~\citep{xu2022opv2v}}
& CMP~\citep{wang2025cmp} 
& 0.327 & 0.941 & 1.833
& 0.501 & 1.840 & 3.982
& 0.711 & 0.265 \\

& UniV2X~\citep{yu2025univ2x} 
& 1.301 & 2.412 & 3.562
& 1.585 & 3.603 & 5.897
& 0.453 & $-0.165$ \\

& \textbf{\sysname ({Ours})} 
& \textbf{0.181} & \textbf{0.625} & \textbf{1.374}
& \textbf{0.282} & \textbf{1.307} & \textbf{3.261}
& \textbf{0.893} & \textbf{0.441} \\

\midrule

\multirow{3}{*}{CooperScene~\citep{wu2026cooperscene}}
& CMP~\citep{wang2025cmp}
& \textbf{0.302} & \textbf{0.499} & \textbf{0.757}
& \textbf{0.345} & \textbf{0.775} & \textbf{1.424}
& 0.219 & 0.185 \\

& UniV2X~\citep{yu2025univ2x} 
& 1.047 & 1.743 & 2.656
& 1.154 & 2.617 & 4.695
& 0.143 & $-0.050$ \\

& \textbf{\sysname ({Ours})} 
& 0.324 & 0.573 & 0.924
& 0.366 & 0.940 & 1.807
& \textbf{0.723} & \textbf{0.490} \\

\midrule

\multirow{3}{*}{V2X-Seq~\citep{yu2023v2xseq}}
& CMP~\citep{wang2025cmp} 
& \textbf{0.354} & 0.965 & 1.875
& 0.520 & 1.985 & 4.308
& 0.222 & 0.131 \\

& UniV2X~\citep{yu2025univ2x} 
& 1.010 & 1.931 & 3.047
& 1.176 & 3.041 & 5.496
& 0.318 & $-0.033$ \\

& \textbf{\sysname ({Ours})} 
& 0.366 & \textbf{0.642} & \textbf{1.019}
& \textbf{0.409} & \textbf{1.008} & \textbf{1.873}
& \textbf{0.803} & \textbf{0.480} \\

\bottomrule
\end{tabular}}
\vspace{0mm}
\end{table}
\begin{table}[!tbp]
  \caption{Cooperative detection results.}
  \label{tab:det}
  \vspace{-1mm}
  \centering
  \footnotesize
  \renewcommand{\arraystretch}{1.05}
  \setlength{\tabcolsep}{3.5pt}
  \resizebox{\linewidth}{!}{%
  \begin{tabular}{llcccc|cccc}
  \toprule
  & & \multicolumn{4}{c|}{AP$_{\mathrm{BEV}}\uparrow$} & \multicolumn{4}{c}{AP$_{\mathrm{3D}}\uparrow$} \\
  Dataset & Method & @0.3 & @0.5 & @0.7 & mean & @0.3 & @0.5 & @0.7 & mean \\
  \midrule

  \multirow{4}{*}{OPV2V~\citep{xu2022opv2v}}
  & CoBEVT~\citep{xu2022cobevt}
  & 0.884 & 0.869 & 0.685 & 0.813
  & 0.836 & 0.783 & 0.499 & 0.706 \\

  & ERMVP~\citep{zhang2024ermvp}
  & 0.905 & 0.902 & 0.878 & 0.895
  & 0.858 & 0.837 & 0.716 & 0.803 \\

  & CoSDH~\citep{xu2025cosdh}
  & 0.890 & 0.885 & 0.843 & 0.873
  & 0.846 & 0.819 & 0.680 & 0.782 \\

  & \textbf{\sysname (Ours)}
  & \textbf{0.965} & \textbf{0.955} & \textbf{0.913} & \textbf{0.944}
  & \textbf{0.904} & \textbf{0.880} & \textbf{0.785} & \textbf{0.856} \\

  \midrule

  \multirow{4}{*}{CooperScene~\citep{wu2026cooperscene}}
  & CoBEVT~\citep{xu2022cobevt}
  & 0.767 & 0.680 & 0.348 & 0.598
  & 0.737 & 0.554 & 0.150 & 0.480 \\

  & ERMVP~\citep{zhang2024ermvp}
  & 0.872 & 0.801 & 0.545 & 0.739
  & 0.835 & 0.707 & 0.332 & 0.625 \\

  & CoSDH~\citep{xu2025cosdh}
  & 0.826 & 0.722 & 0.450 & 0.666
  & 0.692 & 0.295 & 0.067 & 0.351 \\

  & \textbf{\sysname (Ours)}
  & \textbf{0.908} & \textbf{0.838} & \textbf{0.573} & \textbf{0.773}
  & \textbf{0.873} & \textbf{0.745} & \textbf{0.353} & \textbf{0.657} \\

  \midrule

  \multirow{4}{*}{V2X-Seq~\citep{yu2023v2xseq}}
  & CoBEVT~\citep{xu2022cobevt}
  & 0.541 & 0.492 & 0.344 & 0.459
  & 0.525 & 0.410 & 0.132 & 0.356 \\

  & ERMVP~\citep{zhang2024ermvp}
  & 0.729 & 0.642 & 0.480 & 0.617
  & 0.709 & 0.564 & 0.269 & 0.514 \\

  & CoSDH~\citep{xu2025cosdh}
  & 0.671 & 0.600 & 0.400 & 0.557
  & 0.628 & 0.438 & 0.102 & 0.390 \\

  & \textbf{\sysname (Ours)}
  & \textbf{0.837} & \textbf{0.741} & \textbf{0.578} & \textbf{0.719}
  & \textbf{0.804} & \textbf{0.648} & \textbf{0.324} & \textbf{0.592} \\

  \bottomrule
  \end{tabular}}
  \vspace{0mm}
\end{table}

\begin{table}[!t]
\caption{Robustness experiments on LiDAR degradation (three cooperative agents on OPV2V dataset). Left: 3D detection mAP at different severity. Right: forecasting at moderate severity.}
\label{tab:robust}
\vspace{-1mm}
\centering
\footnotesize
\renewcommand{\arraystretch}{1.1}
\setlength{\tabcolsep}{2.5pt}
\begin{minipage}[t]{0.49\linewidth}\centering
\resizebox{\linewidth}{!}{%
\begin{tabular}{l|cc|cc|cc}
\toprule
& \multicolumn{2}{c|}{Low} & \multicolumn{2}{c|}{Moderate} & \multicolumn{2}{c}{High} \\
Corruption & L & L+C & L & L+C & L & L+C \\
\midrule
 None (clean) & \textbf{0.876} & 0.863 & \textbf{0.876} & 0.863 & \textbf{0.876} & 0.863 \\
Fog attenuation & \textbf{0.841} & 0.827 & 0.749 & \textbf{0.752} & 0.460 & \textbf{0.573} \\
Beam reduction & \textbf{0.831} & 0.822 & 0.460 & \textbf{0.576} & 0.071 & \textbf{0.320} \\
LiDAR missing & 0.600 & \textbf{0.653} & 0.328 & \textbf{0.507} & 0.126 & \textbf{0.388} \\
\bottomrule
\end{tabular}}
\end{minipage}\hfill
\begin{minipage}[t]{0.49\linewidth}\centering
\resizebox{\linewidth}{!}{%
\begin{tabular}{l|cc|cc|cc}
\toprule
& \multicolumn{2}{c|}{\minade@5s$\downarrow$} & \multicolumn{2}{c|}{Cov.$\uparrow$} & \multicolumn{2}{c}{EPA$\uparrow$} \\
Corruption & L & L+C & L & L+C & L & L+C \\
\midrule
 None (clean) & \textbf{1.365} & 1.484 & \textbf{0.911} & 0.888 & \textbf{0.417} & 0.392 \\
Fog attenuation & \textbf{1.347} & 1.475 & 0.781 & \textbf{0.809} & \textbf{0.378} & 0.367 \\
Beam reduction & \textbf{1.534} & 1.776 & 0.327 & \textbf{0.631} & 0.126 & \textbf{0.238} \\
LiDAR missing & \textbf{1.633} & 1.820 & 0.187 & \textbf{0.579} & 0.065 & \textbf{0.211} \\
\bottomrule
\end{tabular}}
\end{minipage}
\par\vspace{\dimexpr\floatsep-0mm\relax}%
\caption{Robustness experiments on camera degradation (three cooperative agents on OPV2V dataset). Left: 3D detection mAP at different severity. Right: forecasting at moderate severity.}
\label{tab:robust-cam}
\vspace{-1mm}
\begin{minipage}[t]{0.49\linewidth}\centering
\resizebox{\linewidth}{!}{%
\begin{tabular}{l|cc|cc|cc}
\toprule
& \multicolumn{2}{c|}{Low} & \multicolumn{2}{c|}{Moderate} & \multicolumn{2}{c}{High} \\
Corruption & L & L+C & L & L+C & L & L+C \\
\midrule
 None (clean) & \textbf{0.876} & 0.863 & \textbf{0.876} & 0.863 & \textbf{0.876} & 0.863 \\
Darkening & \textbf{0.876} & 0.868 & \textbf{0.876} & 0.872 & 0.876 & \textbf{0.876} \\
Camera missing & \textbf{0.876} & 0.868 & \textbf{0.876} & 0.873 & 0.876 & \textbf{0.877} \\
\bottomrule
\end{tabular}}
\end{minipage}\hfill
\begin{minipage}[t]{0.49\linewidth}\centering
\resizebox{\linewidth}{!}{%
\begin{tabular}{l|cc|cc|cc}
\toprule
& \multicolumn{2}{c|}{\minade@5s$\downarrow$} & \multicolumn{2}{c|}{Cov.$\uparrow$} & \multicolumn{2}{c}{EPA$\uparrow$} \\
Corruption & L & L+C & L & L+C & L & L+C \\
\midrule
 None (clean) & \textbf{1.365} & 1.484 & \textbf{0.911} & 0.888 & \textbf{0.417} & 0.392 \\
Darkening & \textbf{1.365} & 1.482 & \textbf{0.911} & 0.887 & \textbf{0.417} & 0.391 \\
Camera missing & \textbf{1.365} & 1.484 & \textbf{0.911} & 0.887 & \textbf{0.417} & 0.390 \\
\bottomrule
\end{tabular}}
\end{minipage}
\vspace{-3mm}
\end{table}

\parab{Detection.}
\label{sec:det}
Table~\ref{tab:det} compares the detections of the jointly fine-tuned models of Table~\ref{tab:motion} with published cooperative detectors under the unified protocol. On OPV2V, \sysname attains the highest AP at every IoU threshold, and the margin increases with the threshold (an AP$_{\mathrm{3D}}$@0.7 of 0.785 against 0.716 for ERMVP, the strongest published detector, and 0.499 for CoBEVT), which indicates more accurate localization. On CooperScene, \sysname also leads at every threshold in both AP$_{\mathrm{BEV}}$ and AP$_{\mathrm{3D}}$, with an AP$_{\mathrm{3D}}$@0.7 of 0.353 against 0.332 for ERMVP. The drop from the simulated to the real-world dataset is also smaller. From OPV2V to V2X-Seq, the AP$_{\mathrm{BEV}}$@0.5 of \sysname decreases by 22\,\% against 43\,\% for CoBEVT, the detector of CMP, and its AP$_{\mathrm{3D}}$@0.5 by 26\,\% against 48\,\%. Appendix~\ref{app:det} reports additional datasets and configurations.

\subsection{Robustness to sensor degradation}
\label{sec:robust}

Tables~\ref{tab:robust} and~\ref{tab:robust-cam} evaluate whether the two modalities compensate for each other when the sensors of every agent are degraded. LiDAR and camera corruptions are emulated at low, moderate and high severity on OPV2V with three cooperative agents (Appendix~\ref{app:robust}).

\parab{Detection.}
The camera contributes more as LiDAR degrades (Table~\ref{tab:robust}). In this table the LiDAR of every agent is degraded while the cameras are unchanged, L denotes cooperative LiDAR, and L+C denotes cooperative LiDAR + camera. The LiDAR + camera model is 1.3 mAP$_{\mathrm{3D}}$ points below the LiDAR model on clean data, but under high-severity beam reduction it retains an mAP$_{\mathrm{3D}}$ of 0.320 against 0.071, and 0.388 against 0.126 with LiDAR missing. Conversely, darkening or removing the cameras changes the mAP$_{\mathrm{3D}}$ of the fusion model by at most 1.4 points (Table~\ref{tab:robust-cam}). A single agent shows the same pattern with larger margins (Table~\ref{tab:robust-full}, Appendix~\ref{app:robust}).

\begin{figure}[t]
\centering
\includegraphics[width=\linewidth]{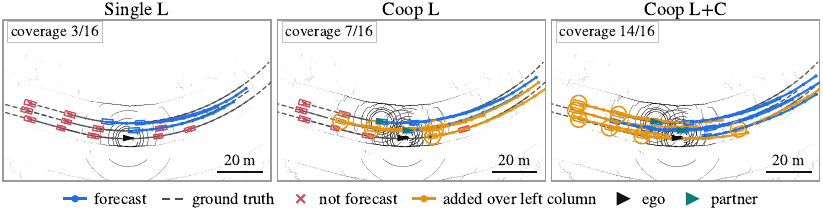}
\vspace{-2mm}
\caption{Forecasts of three model settings on an OPV2V scene under LiDAR beam reduction.}
\label{fig:qual-deg}
\vspace{0mm}
\end{figure}

\parab{Forecasting.}
Cooperation alone does not compensate for LiDAR loss. At moderate severity, the cooperative LiDAR-only model forecasts 32.7\,\% of eligible vehicles under beam reduction and 18.7\,\% with LiDAR missing, against 63.1\,\% and 57.9\,\% for cooperative fusion, and its EPA falls to 0.126 and 0.065, against 0.238 and 0.211. The camera again improves coverage and EPA rather than per-agent error, and the \minade\ of the fusion model is higher because it also forecasts the distant vehicles that the LiDAR-only model loses (Appendix~\ref{app:samepop}). With LiDAR missing, the fusion model forecasts 3.1$\times$, 1.3$\times$ and 3.9$\times$ as many vehicles as the LiDAR-only model on OPV2V and on the recorded data of CooperScene and V2X-Seq (Table~\ref{tab:robust-real}), and Figure~\ref{fig:qual-deg} shows one such scene.

\subsection{Communication cost and latency}
\label{sec:comm}
\begin{table}[!t]
\centering
\renewcommand{\arraystretch}{0.95}
\setlength{\tabcolsep}{3pt}
\begin{minipage}[t]{0.40\linewidth}\centering
\caption{Communication cost (OPV2V cooperative LiDAR feature exchange).}
\label{tab:comm}
\vspace{-1.5mm}
\footnotesize
\resizebox{\linewidth}{!}{%
\begin{tabular}{lccc}
\toprule
Exchange & Payload & mAP$_{\mathrm{BEV}}\uparrow$ & mAP$_{\mathrm{3D}}\uparrow$ \\
\midrule
Dense fp16 & 18\,MB & \textbf{0.969} & \textbf{0.903} \\
Top-k 0.5\,\% + int8 & 50\,KB & 0.955 & 0.899 \\
Top-k 0.15\,\% + int8 & 13.5\,KB & 0.954 & 0.888 \\
No partner & 0 & 0.926 & 0.830 \\
\bottomrule
\end{tabular}}
\end{minipage}\hfill
\begin{minipage}[t]{0.58\linewidth}\centering
\caption{Partner latency at test time (OPV2V cooperative LiDAR feature exchange with map integration).}
\label{tab:latency-main}
\vspace{-1.5mm}
\footnotesize
\resizebox{\linewidth}{!}{%
\begin{tabular}{l|cccc|cccc}
\toprule
& \multicolumn{4}{c|}{\minade@5s$\downarrow$} & \multicolumn{4}{c}{EPA$\uparrow$} \\
Training-time delay & 0\,ms & 100\,ms & 200\,ms & Async & 0\,ms & 100\,ms & 200\,ms & Async \\
\midrule
None & \textbf{1.417} & 1.510 & 1.634 & 1.644 & \textbf{0.393} & 0.357 & 0.106 & 0.220 \\
Random, 0--200\,ms & 1.434 & \textbf{1.451} & \textbf{1.456} & \textbf{1.444} & 0.390 & \textbf{0.385} & \textbf{0.378} & \textbf{0.385} \\
\bottomrule
\end{tabular}}
\end{minipage}
\vspace{-3mm}
\end{table}

Exchanging dense BEV features requires 18\,MB per partner per frame. Training the detector with top-k sparsification and int8 quantization reduces the payload by three orders of magnitude (Table~\ref{tab:comm}). At 13.5\,KB, detection loses 1.5 mAP$_{\mathrm{BEV}}$ points and forecasting is nearly unchanged, with a \minade@5s of 1.410\,m against 1.405\,m and an EPA of 0.395 against 0.406 (Table~\ref{tab:comm-plug}). Table~\ref{tab:latency-main} evaluates partner delay. A delay of 200\,ms reduces EPA to 0.106 for a detector trained without delay, whereas training with random delays of 0--200\,ms keeps it at 0.378. The same holds when each partner has an independent random delay of 0--200\,ms (Async), with an EPA of 0.385 against 0.220.

\subsection{Ablation study}
\label{sec:ablation}

\begin{table}[!th]
\caption{Single-factor ablation on OPV2V against the reference configuration.} 
\vspace{-1mm}
\label{tab:abl-axes}
\centering
\footnotesize
\renewcommand{\arraystretch}{1.1}
\setlength{\tabcolsep}{4pt}
\begin{tabular}{llccc}
\toprule
Factor & Setting & \minade@5s$\downarrow$ & Cov.$\uparrow$ & EPA$\uparrow$ \\
\midrule
Reference   & 3 agents, LiDAR, lane priors, staged training & 1.365 & 0.911 & 0.417 \\
Agents      & 1 agent (no cooperation) & 1.404 & 0.878 & 0.434 \\
Agents      & 5 agents & 1.445 & \textbf{0.937} & 0.420 \\
Sensors     & LiDAR + camera & 1.405 & 0.888 & 0.426 \\
Lane priors & Removed & 1.857 & 0.911 & 0.294 \\
Training    & Joint fine-tuning, history anchored at ground truth & 1.338 & 0.906 & 0.430 \\
Training    & Joint fine-tuning, history anchored at the tracker prediction & \textbf{1.294} & 0.904 & \textbf{0.456} \\
\bottomrule
\end{tabular}

\vspace{0mm}
\end{table}

\begin{table}[!htb]
\centering
\footnotesize
\renewcommand{\arraystretch}{1.1}
\setlength{\tabcolsep}{4pt}
\begin{minipage}[t]{0.44\linewidth}
\vspace{0pt}\centering
\parbox[t][0.8cm][t]{\linewidth}{\captionof{table}{Inputs to the motion head on a frozen tracker (cooperative, map, OPV2V).}
\label{tab:abl-hist}}
\shrinkfit{%
\setlength{\tabcolsep}{2.5pt}%
\begin{tabular}{lccc}
\toprule
Inputs & \minade@5s$\downarrow$ & Cov.$\uparrow$ & EPA$\uparrow$ \\
\midrule
History only & \textbf{1.295} & 0.911 & 0.422 \\
Track query only & 5.908 & 0.911 & 0.148 \\
History + query (concatenation) & 1.439 & 0.911 & 0.413 \\
History + gated query & 1.326 & 0.911 & \textbf{0.450} \\
\bottomrule
\end{tabular}}
\end{minipage}\hfill
\begin{minipage}[t]{0.54\linewidth}
\vspace{0pt}\centering
\parbox[t][0.8cm][t]{\linewidth}{\captionof{table}{Training-time history source (single agent, OPV2V).}
\label{tab:abl-src}}
\shrinkfit{%
\setlength{\tabcolsep}{3.5pt}%
\begin{tabular}{lccc}
\toprule
Training-time history & \minade@5s$\downarrow$ & Cov.$\uparrow$ & EPA$\uparrow$ \\
\midrule
Current position repeated & 3.990 & \textbf{0.892} & 0.140 \\
Tracker within the 4-frame clip + ground truth & 2.010 & 0.873 & 0.204 \\
Tracker, all 11 positions & \textbf{1.783} & 0.878 & \textbf{0.264} \\
\bottomrule
\end{tabular}}
\end{minipage}
\vspace{0mm}
\end{table}

\parab{Agents, sensors, lane priors and training.} Each factor in Table~\ref{tab:abl-axes} affects a different metric. Cooperation raises coverage from 0.878 with a single agent to 0.911 with three agents and 0.937 with five, while \minade@5s increases with five agents because the added vehicles are distant and sparsely observed. The camera does not improve the results on clean data (\minade@5s 1.405 against 1.365\,m, with two points lower coverage) and helps under sensor degradation (Section~\ref{sec:robust}). Lane priors have the largest effect on accuracy. Removing them raises \minade@5s from 1.365 to 1.857 and lowers EPA from 0.417 to 0.294 at the same coverage (0.911). The choice of lane encoding has a much smaller effect (Appendix~\ref{app:ablation}).
Joint fine-tuning is most effective when each history is anchored at the current prediction of the tracker being updated (Section~\ref{sec:training}). It then reaches a \minade@5s of 1.294\,m and an EPA of 0.456, against 1.338\,m and 0.430 with histories anchored at ground truth (Table~\ref{tab:abl-axes}). The same joint stage improves the cooperative LiDAR + camera model on OPV2V and V2X-Seq. On CooperScene the error and EPA are unchanged and coverage decreases from 0.776 to 0.723 (Table~\ref{tab:joint}).

\parab{Inputs to the motion head.} The track query alone is not a sufficient input because it carries no explicit coordinates, and reaches a \minade@5s of 5.908\,m in the cooperative setting (Table~\ref{tab:abl-hist}). The explicit one-second history enables accurate forecasting, and concatenating the query to it increases the error (1.439 against 1.295\,m). A gate with query dropout keeps the error close to that of the history alone (1.326 against 1.295\,m) and raises EPA from 0.422 to 0.450 at identical coverage. The gate therefore lets the head use the query without the loss of accuracy caused by concatenation.

\parab{Training-time history.} The content of the training-time history also matters (Table~\ref{tab:abl-src}). Repeating the current position gives a \minade@5s of 3.990\,m, histories that take the positions inside the 4-frame training clip from the tracker and the earlier ones from ground truth give 2.010\,m, and histories produced entirely by the deployed tracker give 1.783\,m with the highest EPA (0.264). Relative to histories completed with ground truth, training on the histories of the deployed tracker lowers \minade@5s by 0.23\,m and raises EPA from 0.204 to 0.264. We therefore use these histories throughout.\looseness=-1

\section{Conclusion}
\label{sec:conclusion}

We present \textsc{\sysname}, a cooperative multi-modal end-to-end framework for detection, tracking, and motion forecasting. Under the unified protocol using tracker-generated histories, \textsc{\sysname} achieves 1.374\,m minADE at 5\,s on OPV2V and 1.019\,m on V2X-Seq. Our ablations show that an explicit history is necessary for the forecaster, and that training it on the histories of its own tracker, which the shared graph makes available, and joint fine-tuning each add a further gain. Cooperation also tolerates deployment constraints. A detector trained with random partner delays maintains its EPA at 200\,ms, and a 13.5\,KB payload per partner costs 1.5 mAP$_{\mathrm{BEV}}$ points. Current limitations include memory-constrained joint training, evaluation with at most five agents, reliance on OPV2V for most ablation studies, synchronized partners in the main tables, and the exclusion of planning. Looking forward, cooperative end-to-end systems should carry trajectories explicitly, and the camera mainly improves coverage, which motivates reliability-aware fusion.\looseness=-1

\subsubsection*{Acknowledgments}
This work has taken place in the Collaborative Intelligence Systems Lab (CISL) at UC Riverside. CISL research is supported in part by NSF (ITE-2453817), OUSD (R\&E)/RT\&L (Center of Excellence W911NF-20-2-0267), USDOT (Carnation 69A3552348324, NCST 69A3552348319), and NVIDIA Academic Grant. The views and conclusions contained in this document are those of the authors and should not be interpreted as representing the official policies, either expressed or implied, of the funding agencies.

\subsubsection*{AI use statement}
Generative AI tools were used to assist with software code, experiment orchestration, retrieval and discovery of relevant literature, and drafting and editing portions of the manuscript. All AI-assisted code was reviewed and tested by the authors, and all AI-assisted manuscript text and literature suggestions were reviewed and verified for accuracy and relevance. The experiments were designed and run by the authors, and every numerical result reported in the paper was traced to the corresponding evaluation log or experimental output. The authors take responsibility for the final content of this work, including all text, claims, code, and other artifacts produced with the assistance of generative AI.

\subsubsection*{Ethics statement}
All datasets are public research datasets containing no personal data. Motion prediction for driving is safety-relevant. The models here are research prototypes and are not validated for deployment.

\subsubsection*{Reproducibility statement}
The code, model configurations, dataset converters, and evaluation files used in this work are available at \url{https://github.com/UCR-CISL/CooperTrace}, and the trained models at \url{https://huggingface.co/cisl-hf/CooperTrace}. Section~\ref{sec:setup} specifies the evaluation protocol, Appendix~\ref{app:protocol} documents the metric implementations and procedures used to re-evaluate external baselines, and Appendix~\ref{app:impl} provides hyperparameters, random seeds, container information, and hardware details. The released result files carry the evaluation protocol in their names to avoid ambiguity across evaluation settings.

\FloatBarrier

\bibliographystyle{iclr2027_conference}
\bibliography{refs}
\FloatBarrier
\appendix
\raggedbottom
\setlength{\floatsep}{8pt plus 2pt minus 2pt}
\setlength{\textfloatsep}{10pt plus 2pt minus 2pt}
\setlength{\intextsep}{8pt plus 2pt minus 2pt}
\setlength{\abovecaptionskip}{6pt}
\setlength{\belowcaptionskip}{4pt}
\setcounter{topnumber}{5}
\setcounter{bottomnumber}{5}
\setcounter{totalnumber}{10}
\renewcommand{\topfraction}{0.95}
\renewcommand{\bottomfraction}{0.95}
\renewcommand{\textfraction}{0.05}
\renewcommand{\floatpagefraction}{0.7}
\makeatletter
\setlength{\@fptop}{0pt}
\setlength{\@fpsep}{8pt plus 2pt minus 2pt}
\setlength{\@fpbot}{0pt plus 1fil}
\makeatother
\providecommand{\apptab}{\centering\footnotesize\renewcommand{\arraystretch}{0.95}\setlength{\tabcolsep}{4pt}}
\providecommand{\subtab}[1]{\par\vspace{4pt}{\footnotesize #1}\par\vspace{2pt}}

\FloatBarrier
\section{Detection on additional datasets and the union-label rule}
\label{app:det}
The detection evaluation ranges are $\pm140.8 \times \pm40$\,m for OPV2V, $\pm72 \times \pm72$\,m for CooperScene, and $\pm100.8 \times \pm40$\,m for V2X-Seq. Table~\ref{tab:det} reports the detections of the jointly fine-tuned models, in which the fusion module and the detection head are updated together with the tracker and the forecaster. Table~\ref{tab:detall} reports the detectors before joint fine-tuning on six datasets and in four configurations of \sysname. Its BEV and 3D columns are mAP$_{\mathrm{BEV}}$ and mAP$_{\mathrm{3D}}$, the mean AP over IoU thresholds of 0.3, 0.5 and 0.7, under the union-label evaluation of each dataset. The L+C columns use a fusion detector whose camera branch receives projected LiDAR depth at inference. The LiDAR-independent camera branch of Section~\ref{sec:coop} is evaluated in Tables~\ref{tab:robust}, \ref{tab:robust-cam} and~\ref{tab:robust-real}. V2V4Real provides no camera data and TUMTraf V2X no camera calibration, so their L+C cells are empty.

Table~\ref{tab:union} shows the effect of the label set used to supervise a cooperative detector. A cooperative detector supervised only with the labels visible to the ego vehicle scores below the single-agent detector, and supervision with the union of all agents' labels restores the cooperative gain, which is measured against the single-agent detector in mAP$_{\mathrm{3D}}$ points. OPV2V annotates every vehicle in the scene, so its labels already form the union.

\begin{table}[!htbp]
\caption{Detection of the staged models on six datasets.}
\label{tab:detall}
\apptab
\shrinkfit{%
\begin{tabular}{l|cc|cc|cc|cc}
\toprule
& \multicolumn{2}{c|}{Single L} & \multicolumn{2}{c|}{Single L+C} & \multicolumn{2}{c|}{Coop L} & \multicolumn{2}{c}{Coop L+C} \\
Dataset & BEV$\uparrow$ & 3D$\uparrow$ & BEV$\uparrow$ & 3D$\uparrow$ & BEV$\uparrow$ & 3D$\uparrow$ & BEV$\uparrow$ & 3D$\uparrow$ \\
\midrule
OPV2V~\citep{xu2022opv2v}             & 0.942 & 0.866 & 0.921 & 0.838 & 0.952 & 0.876 & \textbf{0.958} & \textbf{0.882} \\
CooperScene~\citep{wu2026cooperscene} & 0.436 & 0.343 & 0.447 & 0.360 & \textbf{0.764} & \textbf{0.634} & 0.760 & 0.629 \\
V2V4Real~\citep{xu2023v2v4real}       & 0.667 & 0.531 & \na & \na & \textbf{0.820} & \textbf{0.623} & \na & \na \\
DAIR-V2X-C~\citep{yu2022dair}         & 0.727 & 0.633 & 0.723 & 0.628 & \textbf{0.830} & 0.691 & \textbf{0.830} & \textbf{0.698} \\
TUMTraf V2X~\citep{zimmer2024tumtraf} & 0.682 & 0.523 & \na & \na & \textbf{0.902} & \textbf{0.782} & \na & \na \\
V2X-Seq~\citep{yu2023v2xseq}          & 0.614 & 0.489 & 0.644 & 0.535 & \textbf{0.728} & \textbf{0.604} & 0.709 & 0.582 \\
\bottomrule
\end{tabular}}
\end{table}

\begin{table}[!htbp]
\caption{Cooperative detectors supervised with ego-visible labels and with union labels (mAP$_{\mathrm{3D}}$).}
\label{tab:union}
\apptab
\begin{tabular}{lcccc}
\toprule
Dataset & Single$\uparrow$ & Coop, ego-visible labels$\uparrow$ & Coop, union labels$\uparrow$ & Gain \\
\midrule
V2V4Real~\citep{xu2023v2v4real}       & 0.531 & 0.507 & \textbf{0.623} & ${+}9.2$ \\
DAIR-V2X-C~\citep{yu2022dair}         & 0.633 & 0.594 & \textbf{0.691} & ${+}5.8$ \\
OPV2V~\citep{xu2022opv2v}             & 0.866 & \na   & \textbf{0.876} & ${+}1.0$ \\
\bottomrule
\end{tabular}
\end{table}

\FloatBarrier
\section{Gradient audit and memory}
\label{app:grad}
Table~\ref{tab:grad} verifies that the forecasting loss reaches the upstream modules. Its gradient norms are measured on a 4-frame clip with a reduced model, and its parameter counts on the cooperative model. The Tensors column counts parameter tensors, and With grad counts those that receive a non-zero gradient. Table~\ref{tab:mem} reports the memory use that determines which parameters are trained in the joint stage.

\begin{table}[!htbp]
\caption{Gradient audit. Left: gradient norms after one backward pass of the joint loss. Right: parameter tensors that receive a gradient.}
\label{tab:grad}
\apptab
\resizebox{\linewidth}{!}{%
\begin{tabular}[t]{lccc}
\toprule
Module & Tensors & With grad & Grad norm \\
\midrule
Detector BEV trunk & 24 & 18 & 36.83 \\
Track propagation & 64 & 64 & 25.94 \\
Motion head & 45 & 28 & 0.99 \\
Forecasting loss only $\to$ detector trunk & 24 & 16 & 2.27 \\
Frame-1 loss $\to$ frame-0 BEV feature & \na & \na & 0.0035 \\
\bottomrule
\end{tabular}\hspace{1.5em}%
\begin{tabular}[t]{lcc}
\toprule
Module & Tensors & With grad \\
\midrule
Per-agent trunk (frozen) & 107 & 0 \\
Cross-agent fusion & 72 & 72 \\
Detection head & 64 & 64 \\
Tracker & 80 & 76 \\
Motion head & 75 & 53 \\
\bottomrule
\end{tabular}}
\end{table}

\begin{table}[!htbp]
\caption{Peak GPU memory under 4-frame back-propagation through time on 48\,GB GPUs.}
\label{tab:mem}
\apptab
\begin{tabular}{lc}
\toprule
Configuration & Peak memory \\
\midrule
Single-agent joint stage, full detector trainable & 11\,GiB \\
Cooperative joint stage, 3 agents, full trunk trainable & Out of memory (46.3\,GiB at the first clip) \\
Cooperative joint stage, 3 agents, frozen per-agent trunk & 37.4\,GiB \\
\bottomrule
\end{tabular}
\end{table}

\FloatBarrier
\section{Cooperative robustness}
\label{app:robust}
\parab{Corruptions and severities.} Every corruption is applied at test time at three strengths, which we call low, moderate and high. Table~\ref{tab:corrupt-params} lists the parameters of each corruption at each severity. In the cooperative experiments, the sensors of the ego vehicle and of every partner are corrupted together.

\parab{Training-time augmentation.} The LiDAR + camera detectors are trained with the LiDAR input reduced to 3\,\% of its points on a random 25\,\% of the training samples, so that the fusion layer learns to rely on the camera when LiDAR returns are sparse. All other models are trained on clean data.

\parab{Results.} Tables~\ref{tab:robust} and~\ref{tab:robust-cam} of the main text report the cooperative models. Table~\ref{tab:robust-full} gives their single-agent counterparts, Table~\ref{tab:robust-coop} lists all corruptions at moderate severity for the cooperative models, Table~\ref{tab:robust-coop-sev} extends coverage and EPA to the three severities, and Table~\ref{tab:robust-real} repeats the study on the recorded sensor data of CooperScene and V2X-Seq. In all of them, L denotes the LiDAR-only model, L+C the LiDAR + camera model, and C the camera-only model, which is jointly fine-tuned. The LiDAR-only model is unaffected by camera corruptions, so in Table~\ref{tab:robust-coop} its motion-blur and fog + motion-blur rows repeat its clean and fog rows, and in Table~\ref{tab:robust-real} its camera-missing row repeats its clean row. The clean L+C row of Table~\ref{tab:robust-coop} is evaluated with the checkpoint used for the degraded rows, which differs from the staged checkpoint of Table~\ref{tab:abl-axes}. In Table~\ref{tab:robust-real}, mAP$_{\mathrm{3D}}$ follows the evaluation of Table~\ref{tab:det}, and \minade\ is averaged over the agents covered by each model.

\begin{table}[!htbp]
\caption{Single-agent counterparts of Tables~\ref{tab:robust} and~\ref{tab:robust-cam} on OPV2V, in the same layout. (a) L and L+C. (b) Camera only (C) and L+C.}
\label{tab:robust-full}
\apptab
\setlength{\tabcolsep}{3pt}
\subtab{(a) LiDAR degraded, camera clean}
\resizebox{\linewidth}{!}{%
\begin{tabular}{l|cc|cc|cc|cc|cc|cc}
\toprule
& \multicolumn{6}{c|}{mAP$_{\mathrm{3D}}\uparrow$} & \multicolumn{6}{c}{Forecasting at moderate severity} \\
& \multicolumn{2}{c|}{Low} & \multicolumn{2}{c|}{Moderate} & \multicolumn{2}{c|}{High} & \multicolumn{2}{c|}{\minade@5s$\downarrow$} & \multicolumn{2}{c|}{Cov.$\uparrow$} & \multicolumn{2}{c}{EPA$\uparrow$} \\
Corruption & L & L+C & L & L+C & L & L+C & L & L+C & L & L+C & L & L+C \\
\midrule
None (clean)     & \textbf{0.866} & 0.812 & \textbf{0.866} & 0.812 & \textbf{0.866} & 0.812 & \textbf{1.404} & 1.473 & \textbf{0.878} & 0.868 & \textbf{0.434} & 0.418 \\
Fog attenuation  & \textbf{0.800} & 0.749 & 0.599 & \textbf{0.648} & 0.268 & \textbf{0.431} & \textbf{1.392} & 1.493 & 0.660 & \textbf{0.777} & 0.324 & \textbf{0.375} \\
Beam reduction   & \textbf{0.768} & 0.724 & 0.216 & \textbf{0.443} & 0.002 & \textbf{0.210} & \textbf{1.546} & 1.731 & 0.160 & \textbf{0.617} & 0.068 & \textbf{0.266} \\
Point dropout    & \textbf{0.858} & 0.803 & \textbf{0.769} & 0.735 & 0.306 & \textbf{0.526} & \textbf{1.435} & 1.520 & 0.791 & \textbf{0.830} & 0.385 & \textbf{0.393} \\
Gaussian noise   & \textbf{0.866} & 0.811 & \textbf{0.837} & 0.795 & 0.652 & \textbf{0.727} & \textbf{1.420} & 1.503 & 0.842 & \textbf{0.853} & \textbf{0.408} & 0.405 \\
Sector occlusion & \textbf{0.722} & 0.720 & 0.659 & \textbf{0.676} & 0.567 & \textbf{0.613} & \textbf{1.549} & 1.646 & 0.795 & \textbf{0.828} & 0.353 & \textbf{0.364} \\
LiDAR missing    & 0.305 & \textbf{0.528} & 0.081 & \textbf{0.409} & 0.003 & \textbf{0.326} & \textbf{1.399} & 1.785 & 0.060 & \textbf{0.609} & 0.029 & \textbf{0.249} \\
\bottomrule
\end{tabular}}
\subtab{(b) Camera degraded, LiDAR clean}
\resizebox{\linewidth}{!}{%
\begin{tabular}{l|cc|cc|cc|cc|cc|cc}
\toprule
& \multicolumn{6}{c|}{mAP$_{\mathrm{3D}}\uparrow$} & \multicolumn{6}{c}{Forecasting at moderate severity} \\
& \multicolumn{2}{c|}{Low} & \multicolumn{2}{c|}{Moderate} & \multicolumn{2}{c|}{High} & \multicolumn{2}{c|}{\minade@5s$\downarrow$} & \multicolumn{2}{c|}{Cov.$\uparrow$} & \multicolumn{2}{c}{EPA$\uparrow$} \\
Corruption & C & L+C & C & L+C & C & L+C & C & L+C & C & L+C & C & L+C \\
\midrule
None (clean)   & 0.333 & \textbf{0.812} & 0.333 & \textbf{0.812} & 0.333 & \textbf{0.812} & 1.614 & \textbf{1.473} & 0.582 & \textbf{0.868} & 0.184 & \textbf{0.418} \\
Darkening      & 0.316 & \textbf{0.816} & 0.226 & \textbf{0.805} & 0.000 & \textbf{0.802} & 1.680 & \textbf{1.449} & 0.443 & \textbf{0.827} & 0.126 & \textbf{0.403} \\
Motion blur    & 0.220 & \textbf{0.805} & 0.051 & \textbf{0.767} & 0.007 & \textbf{0.811} & 2.267 & \textbf{1.466} & 0.106 & \textbf{0.799} & $-0.031$ & \textbf{0.382} \\
Camera missing & 0.219 & \textbf{0.820} & 0.080 & \textbf{0.832} & 0.000 & \textbf{0.842} & 2.534 & \textbf{1.491} & 0.184 & \textbf{0.893} & $-0.480$ & \textbf{0.422} \\
\bottomrule
\end{tabular}}
\end{table}

\begin{table}[!htbp]
\caption{All corruptions at moderate severity for the cooperative models of Table~\ref{tab:robust} (OPV2V~\citep{xu2022opv2v}, staged training).}
\label{tab:robust-coop}
\apptab
\begin{tabular}{l|cc|cc|cc}
\toprule
& \multicolumn{2}{c|}{\minade@5s$\downarrow$} & \multicolumn{2}{c|}{Cov.$\uparrow$} & \multicolumn{2}{c}{EPA$\uparrow$} \\
Corruption & L & L+C & L & L+C & L & L+C \\
\midrule
None (clean)         & \textbf{1.365} & 1.484 & \textbf{0.911} & 0.888 & \textbf{0.417} & 0.392 \\
Fog attenuation      & \textbf{1.347} & 1.475 & 0.781 & \textbf{0.809} & \textbf{0.378} & 0.367 \\
Beam reduction       & \textbf{1.534} & 1.776 & 0.327 & \textbf{0.631} & 0.126 & \textbf{0.238} \\
Point dropout        & \textbf{1.386} & 1.510 & \textbf{0.864} & 0.860 & \textbf{0.402} & 0.376 \\
Gaussian noise       & \textbf{1.367} & 1.503 & \textbf{0.897} & 0.888 & \textbf{0.400} & 0.389 \\
Snow                 & \textbf{1.453} & 1.529 & 0.664 & \textbf{0.748} & 0.286 & \textbf{0.321} \\
Sector occlusion     & \textbf{1.506} & 1.607 & 0.814 & \textbf{0.851} & 0.331 & \textbf{0.350} \\
LiDAR missing        & \textbf{1.633} & 1.820 & 0.187 & \textbf{0.579} & 0.065 & \textbf{0.211} \\
Motion blur (camera) & \textbf{1.365} & 1.491 & \textbf{0.911} & 0.854 & \textbf{0.417} & 0.376 \\
Fog + motion blur    & \textbf{1.347} & 1.485 & \textbf{0.781} & 0.733 & \textbf{0.378} & 0.345 \\
\bottomrule
\end{tabular}
\end{table}

\begin{table}[!htbp]
\caption{Cooperative robustness at low, moderate and high severity (OPV2V), same models as Table~\ref{tab:robust-coop}. Left: coverage. Right: EPA.}
\label{tab:robust-coop-sev}
\apptab
\setlength{\tabcolsep}{2.5pt}
\begin{minipage}[t]{0.49\linewidth}\centering
\resizebox{\linewidth}{!}{%
\begin{tabular}{l|cc|cc|cc}
\toprule
& \multicolumn{6}{c}{Cov.$\uparrow$} \\
& \multicolumn{2}{c|}{Low} & \multicolumn{2}{c|}{Moderate} & \multicolumn{2}{c}{High} \\
Corruption & L & L+C & L & L+C & L & L+C \\
\midrule
None (clean)     & \textbf{0.911} & 0.888 & \textbf{0.911} & 0.888 & \textbf{0.911} & 0.888 \\
Fog attenuation  & \textbf{0.874} & 0.863 & 0.781 & \textbf{0.809} & 0.364 & \textbf{0.647} \\
Beam reduction   & 0.863 & 0.863 & 0.327 & \textbf{0.631} & 0.000 & \textbf{0.352} \\
Point dropout    & \textbf{0.905} & 0.885 & \textbf{0.864} & 0.860 & 0.560 & \textbf{0.727} \\
Gaussian noise   & \textbf{0.911} & 0.890 & \textbf{0.897} & 0.888 & 0.849 & \textbf{0.864} \\
Snow             & \textbf{0.884} & 0.873 & 0.664 & \textbf{0.748} & 0.285 & \textbf{0.496} \\
Sector occlusion & 0.864 & \textbf{0.868} & 0.814 & \textbf{0.851} & 0.737 & \textbf{0.821} \\
LiDAR missing    & 0.561 & \textbf{0.726} & 0.187 & \textbf{0.579} & 0.008 & \textbf{0.457} \\
\bottomrule
\end{tabular}}
\end{minipage}\hfill
\begin{minipage}[t]{0.49\linewidth}\centering
\resizebox{\linewidth}{!}{%
\begin{tabular}{l|cc|cc|cc}
\toprule
& \multicolumn{6}{c}{EPA$\uparrow$} \\
& \multicolumn{2}{c|}{Low} & \multicolumn{2}{c|}{Moderate} & \multicolumn{2}{c}{High} \\
Corruption & L & L+C & L & L+C & L & L+C \\
\midrule
None (clean)     & \textbf{0.417} & 0.392 & \textbf{0.417} & 0.392 & \textbf{0.417} & 0.392 \\
Fog attenuation  & \textbf{0.411} & 0.378 & \textbf{0.378} & 0.367 & 0.168 & \textbf{0.272} \\
Beam reduction   & \textbf{0.398} & 0.374 & 0.126 & \textbf{0.238} & 0.000 & \textbf{0.095} \\
Point dropout    & \textbf{0.417} & 0.390 & \textbf{0.402} & 0.376 & 0.235 & \textbf{0.297} \\
Gaussian noise   & \textbf{0.417} & 0.390 & \textbf{0.400} & 0.389 & 0.349 & \textbf{0.368} \\
Snow             & \textbf{0.394} & 0.381 & 0.286 & \textbf{0.321} & 0.104 & \textbf{0.197} \\
Sector occlusion & 0.367 & \textbf{0.368} & 0.331 & \textbf{0.350} & 0.286 & \textbf{0.325} \\
LiDAR missing    & 0.236 & \textbf{0.303} & 0.065 & \textbf{0.211} & 0.002 & \textbf{0.143} \\
\bottomrule
\end{tabular}}
\end{minipage}
\end{table}

\begin{table}[!htbp]
\caption{Robustness on recorded real-world sensor data at moderate severity (cooperative models).}
\label{tab:robust-real}
\apptab
\setlength{\tabcolsep}{3.5pt}
\resizebox{\linewidth}{!}{%
\begin{tabular}{ll|cc|cc|cc|cc}
\toprule
& & \multicolumn{2}{c|}{mAP$_{\mathrm{3D}}\uparrow$} & \multicolumn{2}{c|}{\minade@5s$\downarrow$} & \multicolumn{2}{c|}{Cov.$\uparrow$} & \multicolumn{2}{c}{EPA$\uparrow$} \\
Dataset & Corruption & L & L+C & L & L+C & L & L+C & L & L+C \\
\midrule
\multirow{5}{*}{CooperScene~\citep{wu2026cooperscene}}
& None (clean)    & 0.634 & \textbf{0.640} & \textbf{0.897} & 0.926 & 0.771 & \textbf{0.776} & \textbf{0.498} & 0.490 \\
& Fog attenuation & 0.622 & \textbf{0.631} & \textbf{0.886} & 0.914 & 0.689 & \textbf{0.706} & \textbf{0.472} & 0.470 \\
& Beam reduction  & 0.336 & \textbf{0.347} & \textbf{0.945} & 0.980 & 0.400 & \textbf{0.445} & 0.298 & \textbf{0.311} \\
& LiDAR missing   & 0.378 & \textbf{0.413} & \textbf{0.809} & 0.934 & 0.365 & \textbf{0.477} & 0.290 & \textbf{0.331} \\
& Camera missing  & 0.634 & \textbf{0.640} & \textbf{0.897} & 0.927 & 0.771 & \textbf{0.775} & \textbf{0.498} & 0.490 \\
\midrule
\multirow{5}{*}{V2X-Seq~\citep{yu2023v2xseq}}
& None (clean)    & \textbf{0.604} & 0.593 & \textbf{1.010} & 1.036 & \textbf{0.793} & 0.780 & \textbf{0.476} & 0.471 \\
& Fog attenuation & 0.330 & \textbf{0.363} & 1.183 & \textbf{1.178} & 0.451 & \textbf{0.491} & 0.252 & \textbf{0.277} \\
& Beam reduction  & 0.076 & \textbf{0.111} & \textbf{1.588} & 1.805 & 0.054 & \textbf{0.140} & 0.024 & \textbf{0.056} \\
& LiDAR missing   & 0.056 & \textbf{0.155} & 1.808 & \textbf{1.572} & 0.056 & \textbf{0.218} & 0.015 & \textbf{0.090} \\
& Camera missing  & \textbf{0.604} & 0.588 & \textbf{1.010} & 1.044 & \textbf{0.793} & 0.777 & \textbf{0.476} & 0.471 \\
\bottomrule
\end{tabular}}
\end{table}

\begin{table}[!htbp]
\caption{Corruption parameters at each severity.}
\label{tab:corrupt-params}
\apptab
\shrinkfit{%
\begin{tabular}{llccc}
\toprule
Sensor & Corruption & Low & Moderate & High \\
\midrule
\multirow{7}{*}{LiDAR}
& Fog attenuation, extinction (visibility) & 0.005\,m$^{-1}$ (780\,m) & 0.015\,m$^{-1}$ (260\,m) & 0.060\,m$^{-1}$ (65\,m) \\
& Beam reduction, beams kept     & Every 2nd & Every 8th & Every 32nd \\
& Point dropout, points removed  & 10\,\% & 50\,\% & 90\,\% \\
& Gaussian noise, $\sigma$ per coordinate & 0.02\,m & 0.06\,m & 0.10\,m \\
& Snow, beam interception rate   & $5.8\!\times\!10^{-4}$\,m$^{-1}$ & $2.2\!\times\!10^{-3}$\,m$^{-1}$ & $5.2\!\times\!10^{-3}$\,m$^{-1}$ \\
& Sector occlusion, wedge width  & 60$^\circ$ & 90$^\circ$ & 120$^\circ$ \\
& LiDAR missing, points kept     & 10\,\% & 3\,\% & 1\,\% \\
\midrule
\multirow{3}{*}{Camera}
& Darkening, brightness scale    & 0.60 & 0.30 & 0.10 \\
& Motion blur, line kernel       & 5\,px & 13\,px & 21\,px \\
& Camera missing, probability that a view is blanked & 0.30 & 0.70 & 1.00 \\
\bottomrule
\end{tabular}}
\end{table}

\FloatBarrier
\section{Qualitative examples}
\label{app:qual}
Figures~\ref{fig:qual} and~\ref{fig:qual-deg} of the main text draw each scene in the ego frame, over the LiDAR points that the model receives. A blue box with a trajectory marks an eligible vehicle that the method forecasts, drawn with its most likely mode. The dashed gray curve is the ground-truth future, and a red crossed box marks an eligible vehicle that receives no forecast. The count in the corner of each panel is the number of forecast vehicles over the number of eligible vehicles. In Figure~\ref{fig:qual}, orange marks the vehicles that only \sysname forecasts. In Figure~\ref{fig:qual-deg}, the point clouds are shown after beam reduction, and orange marks the vehicles gained over the panel to the left.

\FloatBarrier
\section{Additional ablations}
\label{app:ablation}
This section reports one ablation that was run on a configuration other than the reference configuration of Table~\ref{tab:abl-axes}, and is therefore listed separately.

\parab{Lane encoding.} Replacing the eight lane polylines with a BEV raster read by a small CNN, the encoding used by CMP~\citep{wang2025cmp}, gives a \minade@5s of 1.364\,m with a coverage of 0.878 and an EPA of 0.436 for a single agent, against 1.404\,m, 0.878 and 0.434 for polylines. The two encodings differ by 0.04\,m, so the map representation does not explain the differences between the systems in Table~\ref{tab:motion}. The raster encoding was not run in the cooperative setting.

\FloatBarrier
\section{Tracking}
\label{app:track}
\parab{Tracker that feeds the forecaster.} Table~\ref{tab:abl-tracker} compares two ways of building the tracker on the same detector and evaluation. The modular tracker links the detections of consecutive frames with a learned affinity and Hungarian matching. The query-propagation tracker of \sysname carries each object as a learned query from frame to frame. The modular tracker covers more agents, but the histories that it passes to the forecaster are three times as noisy and switch identity 3.4 to 3.8 times as often per matched frame. In the table, Sw./frame is the number of identity switches per matched ground-truth frame, and Noise is the mean per-step position error of the history passed to the forecaster.

\begin{table}[!htbp]
\caption{Tracker that feeds the forecaster (OPV2V~\citep{xu2022opv2v}, staged training, 2\,m center gate).}
\label{tab:abl-tracker}
\apptab
\shrinkfit{%
\begin{tabular}{lccccc}
\toprule
Tracker & MOTA (\%)$\uparrow$ & IDF1 (\%)$\uparrow$ & Sw./frame$\downarrow$ & Noise (m)$\downarrow$ & Cov.$\uparrow$ \\
\midrule
Modular, learned association + Hungarian, single agent & 62.2 & 43.0 & 0.0679 & 0.471 & \textbf{0.945} \\
Query propagation, single agent & 80.4 & 75.1 & 0.0190 & 0.156 & 0.878 \\
Query propagation, 3 agents & 82.9 & 75.7 & 0.0201 & \textbf{0.153} & 0.911 \\
Query propagation, 5 agents & \textbf{84.9} & \textbf{78.0} & \textbf{0.0177} & \na & 0.937 \\
\bottomrule
\end{tabular}}
\end{table}

\parab{Comparison under two protocols.} Table~\ref{tab:track-transfer} reports tracking under the two protocols of Section~\ref{sec:setup}, which are not directly comparable. Part (a) uses the AB3DMOT evaluator~\citep{weng2020ab3dmot} with a 3D-IoU gate on the 16 OPV2V test sequences, which is the protocol of the published baseline. The baseline outputs, CoBEVT~\citep{xu2022cobevt} detections tracked by AB3DMOT, are those released with CMP~\citep{wang2025cmp} and are evaluated by us with the same evaluator. The CMP pipeline re-assigns ground-truth identities to its tracker input, so it produces no false positives and its identity-switch count is not comparable with ours. Part (b) uses CLEAR-MOT~\citep{bernardin2008evaluating} with a 2\,m center gate on the full evaluation set, which matches the positions that the forecaster reads. The \sysname rows of both parts are the models of Table~\ref{tab:motion}, and the CoBEVT + AB3DMOT rows of part (b) are retrained by us and scored on the same frames and ground truth. The last two rows are restricted to the 675 frames that the official UniV2X checkpoint reports at its native 2\,Hz. Our tracker runs at 10\,Hz and is only scored on those frames, so its MOTA is 54.5 there against 62.1 on all frames.

\begin{table}[!htbp]
\caption{Tracking under two protocols. (a) AB3DMOT with a 3D-IoU gate on OPV2V. (b) CLEAR-MOT with a 2\,m center gate on each dataset.}
\label{tab:track-transfer}
\apptab
\subtab{(a) AB3DMOT protocol, OPV2V~\citep{xu2022opv2v}}
\scalebox{0.95}{%
\begin{tabular}{lccccc}
\toprule
Method & sAMOTA$\uparrow$ & AMOTA$\uparrow$ & AMOTP$\uparrow$ & MOTA (\%)$\uparrow$ & IDS$\downarrow$ \\
\midrule
CoBEVT + AB3DMOT~\citep{wang2025cmp} & 0.649 & 0.410 & 0.341 & 63.1 & 4 \\
\textbf{\sysname (Ours)} & \textbf{0.675} & \textbf{0.449} & \textbf{0.364} & \textbf{66.6} & 178 \\
\bottomrule
\end{tabular}}
\subtab{(b) CLEAR-MOT, 2\,m center gate}
\scalebox{0.95}{%
\begin{tabular}{ll|cccc}
\toprule
Dataset & Method & MOTA (\%)$\uparrow$ & IDF1 (\%)$\uparrow$ & MOTP (m)$\downarrow$ & Cov.$\uparrow$ \\
\midrule
OPV2V~\citep{xu2022opv2v} & \textbf{\sysname (Ours)} & 81.9 & 77.7 & 0.123 & 0.893 \\
\midrule
\multirow{2}{*}{CooperScene~\citep{wu2026cooperscene}}
& CoBEVT + AB3DMOT & 21.2 & 37.0 & \textbf{0.259} & 0.219 \\
& \textbf{\sysname (Ours)} & \textbf{57.9} & \textbf{56.7} & 0.338 & \textbf{0.723} \\
\midrule
\multirow{2}{*}{V2X-Seq~\citep{yu2023v2xseq}}
& CoBEVT + AB3DMOT & 26.7 & 42.0 & \textbf{0.216} & 0.222 \\
& \textbf{\sysname (Ours)} & \textbf{62.1} & \textbf{58.1} & 0.323 & \textbf{0.803} \\
\midrule
\multirow{2}{*}{V2X-Seq, 2\,Hz frames}
& UniV2X~\citep{yu2025univ2x} & 6.4 & 24.4 & 0.772 & 0.318 \\
& \textbf{\sysname (Ours)} & \textbf{54.5} & \textbf{57.7} & \textbf{0.330} & \textbf{0.803} \\
\bottomrule
\end{tabular}}
\end{table}

\FloatBarrier
\section{Protocol audits}
\label{app:protocol}
Table~\ref{tab:cmpaudit} compares the motion evaluation of CMP~\citep{wang2025cmp}, audited from its released code, with our protocol. The paragraphs below describe how each external evaluation was reproduced before the corresponding method was re-scored.

\begin{table}[!htbp]
\caption{Motion evaluation of CMP~\citep{wang2025cmp} and of this paper.}
\label{tab:cmpaudit}
\apptab
\begin{tabular}{@{}P{0.17\linewidth}P{0.42\linewidth}P{0.35\linewidth}@{}}
\toprule
Aspect & CMP & \sysname \\
\midrule
Forecast grid & 50 steps at 10\,Hz & Same \\
Error at 5\,s & Mean over steps 1--49 & Mean over steps 1--50 \\
Endpoint at 1\,s and 3\,s & Steps 11 and 31 (1.1\,s and 3.1\,s) & Steps 10 and 30 \\
Identity between prediction and ground truth & Detections filtered at IoU 0.7 against ground truth, tracks re-assigned to the majority ground-truth identity & Greedy center match within 2\,m at evaluation time \\
False positives & Removed before tracking & Kept in the tracker, and unmatched tracks are not scored \\
History validity & All 11 tracker states present, interpolated states included & All 11 states present, at least 3 detections over the track, and a match within the last 3 frames \\
Sample set & Every frame $\times$ every ego $\times$ every observer (130,491 samples) & Every frame $\times$ every ego, with one score per matched track-frame \\
\bottomrule
\end{tabular}
\end{table}

\parab{CMP reproduction.} The released weights of CMP~\citep{wang2025cmp}, evaluated with its released code, give a \minade@5s / \minfde@5s of 1.852 / 4.143\,m for CoBEVT (published: 1.858 / 4.163\,m) and 2.217 / 5.176\,m for SinBEVT (published: 2.222 / 5.185\,m). Per sample, our results match the results uploaded by the authors to within 0.001\,m.

\parab{UniV2X convention.} The evaluator of UniV2X~\citep{yu2025univ2x} prints two motion tables. With its cooperative weights, the EPA table gives a \minade\ and \minfde\ of 0.686 and 0.711\,m, against the published 0.69 and 0.74\,m, and the standard table of the same run gives 2.859 and 5.311\,m. Our scorer gives 2.798 and 4.907\,m on the matched population.

\parab{V2X-Seq common target set.} The true-positive set of UniV2X contains 1,180 samples at 2\,Hz. The common target set, with the same agents and the same 2\,Hz timestamps, contains 4,612 samples and is evaluated in Appendix~\ref{app:external}. A comparison in which the UniV2X forecasts are resampled to 10\,Hz is dominated by the change of rate and is not reported.

\FloatBarrier
\section{Same-population analysis}
\label{app:samepop}
\parab{Agents added by cooperation.} On OPV2V with lane priors, the cooperative LiDAR model forecasts 1,321 vehicle-frames over 194 tracks that the single-agent model never forecasts, with a \minade@5s / \minfde@5s of 2.015 / 4.493\,m and a median distance of 60.7\,m from the ego vehicle.

\parab{LiDAR and LiDAR + camera on the same population.} For the single-agent models with lane priors on the OPV2V test set (Table~\ref{tab:robust-full}), 34,580 track-frames are covered by both models on clean data, with a \minade@5s of 1.390\,m for LiDAR and 1.455\,m for LiDAR + camera, and the sets covered by only one model are of similar size (1,326 and 909 track-frames). Under fog at moderate severity, the 26,713 common track-frames give 1.386 against 1.381\,m. The fusion model additionally covers 5,066 track-frames (346 tracks, 92\,\% of them at 30--60\,m) at 2.084\,m, while the LiDAR-only model covers 275 track-frames that the fusion model drops. The higher own-population error of the fusion model under fog (1.493 against 1.392\,m) therefore reflects the additional agents that it forecasts, not a lower accuracy on the agents that both models cover.

\parab{CMP and \sysname on the same CooperScene agents.} In Table~\ref{tab:motion}, CMP has a lower \minade\ than \sysname on CooperScene at less than a third of the coverage. On the 7,829 agent-frames that both CMP and the single-agent LiDAR model of \sysname forecast, the \minade@5s is 0.759\,m for CMP and 0.621\,m for \sysname, and the \minfde@5s is 1.428 against 1.221\,m. The lower own-population error of CMP therefore reflects the smaller and easier set of agents that it covers.

\parab{Single-agent counterparts.} Table~\ref{tab:single-coop} lists the single-agent LiDAR model next to the cooperative LiDAR model on the three datasets, both with staged training and under the same evaluation. The OPV2V rows are those of Table~\ref{tab:abl-axes}, and the cooperative rows on the real-world datasets those of Table~\ref{tab:robust-real}. Cooperation raises coverage on every dataset and lowers the error on the two real-world datasets. On OPV2V the added vehicles are distant and sparsely observed, so the error changes little.

\begin{table}[!htbp]
\caption{Single-agent and cooperative LiDAR models with staged training under the same evaluation.}
\label{tab:single-coop}
\apptab
\begin{tabular}{l|cc|cc|cc}
\toprule
& \multicolumn{2}{c|}{\minade@5s$\downarrow$} & \multicolumn{2}{c|}{Cov.$\uparrow$} & \multicolumn{2}{c}{EPA$\uparrow$} \\
Dataset & Single & Coop & Single & Coop & Single & Coop \\
\midrule
OPV2V~\citep{xu2022opv2v}             & 1.404 & \textbf{1.365} & 0.878 & \textbf{0.911} & \textbf{0.434} & 0.417 \\
CooperScene~\citep{wu2026cooperscene} & 1.036 & \textbf{0.897} & 0.509 & \textbf{0.771} & 0.311 & \textbf{0.498} \\
V2X-Seq~\citep{yu2023v2xseq}          & 1.029 & \textbf{1.010} & 0.626 & \textbf{0.793} & 0.376 & \textbf{0.476} \\
\bottomrule
\end{tabular}
\end{table}

\parab{Joint fine-tuning.} Table~\ref{tab:joint} compares staged training with joint fine-tuning (Section~\ref{sec:training}). The first row is the reference configuration of Table~\ref{tab:abl-axes}, and the jointly fine-tuned L+C models are those of Table~\ref{tab:motion}. Joint fine-tuning lowers the error and raises EPA on OPV2V and V2X-Seq. On CooperScene the error and EPA are nearly unchanged and coverage decreases.

\begin{table}[!htbp]
\caption{Staged training and joint fine-tuning.}
\label{tab:joint}
\apptab
\begin{tabular}{ll|cc|cc|cc}
\toprule
& & \multicolumn{2}{c|}{\minade@5s$\downarrow$} & \multicolumn{2}{c|}{Cov.$\uparrow$} & \multicolumn{2}{c}{EPA$\uparrow$} \\
Dataset & Model & Staged & Joint & Staged & Joint & Staged & Joint \\
\midrule
\multirow{2}{*}{OPV2V~\citep{xu2022opv2v}}
& Coop L   & 1.365 & \textbf{1.294} & \textbf{0.911} & 0.904 & 0.417 & \textbf{0.456} \\
& Coop L+C & 1.405 & \textbf{1.374} & 0.888 & \textbf{0.893} & 0.426 & \textbf{0.441} \\
\midrule
CooperScene~\citep{wu2026cooperscene} & Coop L+C & 0.926 & \textbf{0.924} & \textbf{0.776} & 0.723 & 0.490 & 0.490 \\
\midrule
V2X-Seq~\citep{yu2023v2xseq} & Coop L+C & 1.036 & \textbf{1.019} & 0.780 & \textbf{0.803} & 0.471 & \textbf{0.480} \\
\bottomrule
\end{tabular}
\end{table}

\FloatBarrier
\section{External baselines}
\label{app:external}
\parab{UniV2X on V2X-Seq.} With the official code and weights of UniV2X~\citep{yu2025univ2x} on V2X-Seq~\citep{yu2023v2xseq}, the lane IoU reproduces the published 16.2\,\% and 17.8\,\% of the two stages exactly, which validates our data preparation. Its AMOTA under our evaluation is 0.11--0.14, against the published 0.239--0.300, which indicates a recall limit of the pipeline and not a defect of the data preparation. Under our union-label detection evaluation, its detection head reaches an mAP$_{\mathrm{BEV}}$ / mAP$_{\mathrm{3D}}$ of 0.131 / 0.013.

\parab{UniV2X on OPV2V and CooperScene.} UniV2X is retrained on OPV2V~\citep{xu2022opv2v} with our implementation of its official four-stage pipeline, using the four cameras of each vehicle and 20 epochs per stage, and is scored at its native 2\,Hz. Its perception range of $\pm51.2$\,m bounds its coverage on our $\pm140.8$\,m evaluation range. The height of its propagated boxes drifts over time, which we also observe with the official checkpoint on V2X-Seq, so its 3D detection metrics are not meaningful under our evaluation. On CooperScene~\citep{wu2026cooperscene}, UniV2X is retrained with the same pipeline, with 10 epochs for the single-vehicle tracking stage and 20 epochs for each of the two cooperative stages.

\parab{CMP on V2X-Seq and CooperScene.} The three detectors of CMP~\citep{wang2025cmp} are retrained by us, and its own AB3DMOT~\citep{weng2020ab3dmot} and MTR~\citep{shi2022mtr} code are used. Of the 48,202 ground-truth boxes of V2X-Seq, CoBEVT~\citep{xu2022cobevt} detects 52\,\% at IoU 0.5 (AP 0.492, against 66\,\% and 0.600 for CoSDH~\citep{xu2025cosdh} and 71\,\% and 0.642 for ERMVP~\citep{zhang2024ermvp} under the same evaluation), AB3DMOT keeps 27\,\% at a precision of 99\,\%, and 22\,\% of the eligible agents reach the forecaster with a complete history. With the released training configuration, the forecaster does not converge on these tracker histories. We identified two causes and corrected both. First, LiDAR detection boxes carry a 180$^\circ$ heading ambiguity that AB3DMOT does not resolve, and 35\,\% of the tracker headings on V2X-Seq point against the direction of travel. MTR rotates every agent into the frame given by this heading, so the ground-truth endpoint falls behind the vehicle for 11.3\,\% of the training samples. Taking the heading from the direction of motion reduces this share to 1.4\,\%. Second, the released collate function keeps only the first record of each batch, so the forecaster is trained with one record per step. Training with batches of eight records removes the oscillation of the validation error. Table~\ref{tab:cmp-fix} lists the effect of these changes, where clip is the gradient-norm clip. Table~\ref{tab:motion} reports the last row of each dataset, which on V2X-Seq additionally uses training augmentation, intention points clustered on the training population, and ground-truth histories for half of the training records. The same two corrections on CooperScene, with batches of four records, lower the \minade@5s of CMP from 0.870 to 0.757\,m at the same coverage, and Table~\ref{tab:motion} reports the corrected model. On OPV2V, Table~\ref{tab:motion} uses the checkpoint released by the authors.

\begin{table}[!htbp]
\caption{Training of the CMP~\citep{wang2025cmp} forecaster on tracker histories. Each row adds a change to the row above.}
\label{tab:cmp-fix}
\apptab
\shrinkfit{%
\begin{tabular}{ll|cc|cc}
\toprule
Dataset & Training configuration & \minade@5s$\downarrow$ & \minfde@5s$\downarrow$ & Cov.$\uparrow$ & EPA$\uparrow$ \\
\midrule
\multirow{4}{*}{V2X-Seq~\citep{yu2023v2xseq}}
& Released configuration & 6.497 & 12.776 & 0.222 & 0.105 \\
& + motion heading, batches of 8, clip 10 & 2.293 & 5.106 & 0.222 & 0.112 \\
& + clip 1000 (released value) & 2.071 & 4.496 & 0.222 & 0.126 \\
& + augmentation, re-clustered anchors, mixed histories & \textbf{1.875} & \textbf{4.308} & 0.222 & \textbf{0.131} \\
\midrule
\multirow{2}{*}{CooperScene~\citep{wu2026cooperscene}}
& Released configuration & 0.870 & 1.677 & 0.219 & \textbf{0.190} \\
& + motion heading, batches of 4 & \textbf{0.757} & \textbf{1.424} & 0.219 & 0.185 \\
\bottomrule
\end{tabular}}
\end{table}

The cooperative CoBEVT detector of CMP is weaker than its non-cooperative SinBEVT on V2X-Seq (mAP$_{\mathrm{BEV}}$ 0.459 against 0.499, forecasting coverage 0.222 against 0.315), whereas the cooperative step of \sysname raises the mAP$_{\mathrm{BEV}}$ from 0.614 to 0.728 and the coverage from 0.626 to 0.793 with the same roadside unit.

\parab{Why the CMP rows omit its trajectory aggregator.} The full CMP configuration, which adds a trajectory aggregator, diverged in four training attempts on CooperScene, including runs with stronger gradient clipping and a lower learning rate. Table~\ref{tab:motion} therefore reports CMP without the aggregator. Its best finite checkpoint with the aggregator reaches a \minade@5s of 2.185\,m and an EPA of 0.172 at the same coverage of 0.219, against 0.870\,m and 0.190 without it under the same training configuration, so the reported row is the stronger of the two.

\parab{V2X-Seq on a common target set.} UniV2X forecasts at 2\,Hz and on a smaller set of agents than \sysname, so Table~\ref{tab:common-set} compares the two methods on the samples that both forecast, with the same agents and the same 2\,Hz timestamps. With our 10\,Hz model, \sysname lowers \minfde@5s by 65.2\,\% and \minade@5s by 64.6\,\%. When \sysname is retrained and evaluated entirely at 2\,Hz, its tracker keeps fewer agents and the common set is smaller, and the reductions are 44.1\,\% and 41.7\,\%. The gap therefore does not come from the frame rate.

\begin{table}[!htbp]
\caption{UniV2X~\citep{yu2025univ2x} and \sysname on the common target set of V2X-Seq~\citep{yu2023v2xseq}.}
\label{tab:common-set}
\apptab
\begin{tabular}{l|cc|cc}
\toprule
& \multicolumn{2}{c|}{10\,Hz model ($n{=}4{,}612$)} & \multicolumn{2}{c}{2\,Hz model ($n{=}3{,}697$)} \\
Method & \minade@5s$\downarrow$ & \minfde@5s$\downarrow$ & \minade@5s$\downarrow$ & \minfde@5s$\downarrow$ \\
\midrule
UniV2X & 2.953 & 5.314 & 1.716 & 2.862 \\
\textbf{\sysname (Ours)} & \textbf{1.045} & \textbf{1.848} & \textbf{1.001} & \textbf{1.601} \\
Reduction & 64.6\,\% & 65.2\,\% & 41.7\,\% & 44.1\,\% \\
\bottomrule
\end{tabular}
\end{table}

\parab{UniV2X box convention.} The predictions of UniV2X are already expressed in our ego frame, but two conventions differ. Both were identified against the ground truth on center-matched pairs and were not fitted to any metric. Its box dimensions are ordered as (width, length) where ours are (length, width), and its heading is $-\psi + \pi/2$ in our frame. With this conversion the median heading difference is $4.1^\circ$ and 86.2\,\% of the pairs fall within $15^\circ$, against $80.3^\circ$ and 10.2\,\% for the raw angle. The correction raises its AP$_{\mathrm{BEV}}$ at IoU 0.3 from 0.182 to 0.219. A check that does not depend on the convention agrees with this level. At a score threshold of 0.2, UniV2X outputs 9,334 boxes for 9,288 ground-truth vehicles, and 41\,\% of those vehicles have a prediction within 2\,m.

\parab{UniMM-V2X and V2XPnP.} UniMM-V2X~\citep{song2026unimm} has released code but no weights, and V2XPnP~\citep{zhou2025v2xpnp} provides no model or code at the time of writing, so neither is included in Table~\ref{tab:motion}.

\FloatBarrier
\section{Communication cost}
\label{app:txladder}
The detectors of Appendices~\ref{app:txladder} and~\ref{app:latency} are fine-tuned from a separate dense checkpoint (mAP$_{\mathrm{BEV}}$ 0.969) and are placed in front of the unchanged tracker and motion head, so their dense, zero-delay rows differ from the reference configuration of Table~\ref{tab:abl-axes}.

\parab{Sparsified and quantized exchange.} Table~\ref{tab:comm-sweep} extends Table~\ref{tab:comm} to smaller payloads, and Table~\ref{tab:comm-plug} evaluates tracking and forecasting when the 13.5\,KB detector replaces the dense detector in front of the unchanged tracker and motion head.

\begin{table}[!htbp]
\apptab
\begin{minipage}[t]{0.43\linewidth}
\vspace{0pt}\centering
\captionof{table}{Detection against payload (cooperative LiDAR, OPV2V).}\label{tab:comm-sweep}
\shrinkfit{%
\begin{tabular}{lccc}
\toprule
Exchange & Payload & mAP$_{\mathrm{BEV}}\uparrow$ & mAP$_{\mathrm{3D}}\uparrow$ \\
\midrule
Dense fp16 & 18\,MB & \textbf{0.969} & \textbf{0.903} \\
Top-k 0.5\,\% + int8 & 50\,KB & 0.955 & 0.899 \\
Top-k 0.15\,\% + int8 & 13.5\,KB & 0.954 & 0.888 \\
Top-k 0.05\,\% + int8 & 4.5\,KB & 0.947 & 0.880 \\
Top-k 0.02\,\% + int8 & 1.8\,KB & 0.942 & 0.872 \\
No partner & 0 & 0.926 & 0.830 \\
\bottomrule
\end{tabular}}
\end{minipage}\hfill
\begin{minipage}[t]{0.55\linewidth}
\vspace{0pt}\centering
\captionof{table}{Tracking and forecasting with dense (18\,MB) and compressed (13.5\,KB) exchange (OPV2V).}\label{tab:comm-plug}
\shrinkfit{%
\begin{tabular}{lcccc}
\toprule
Exchange & MOTA (\%)$\uparrow$ & \minade@5s$\downarrow$ & Cov.$\uparrow$ & EPA$\uparrow$ \\
\midrule
Dense fp16 & \textbf{84.9} & \textbf{1.405} & \textbf{0.909} & \textbf{0.406} \\
Top-k 0.15\,\% + int8 & 81.5 & 1.410 & 0.895 & 0.395 \\
\bottomrule
\end{tabular}}
\end{minipage}
\end{table}

\FloatBarrier
\section{Partner latency}
\label{app:latency}
Table~\ref{tab:latency} delays all partners by whole frames. Part (a) reports forecasting with a detector trained without delay or with random delays of 0--200\,ms, and part (b) reports detection with delay-augmented training, without and with the delay-aware fusion. The data are recorded at 10\,Hz, so a delay of 50\,ms cannot be emulated. Without delay in training, a delay of 200\,ms reduces EPA from 0.393 to 0.106. Training with random delays removes almost all of this loss at a cost of 0.017\,m when the partners are synchronized. Providing the delay of each partner to the fusion as a learned embedding added to its BEV features does not improve the result further (Table~\ref{tab:latency}b), so the gain comes from the delay augmentation.

\begin{table}[!htbp]
\caption{Partner delay at test time (cooperative LiDAR with map, OPV2V). (a) Forecasting. (b) Detection.}
\label{tab:latency}
\apptab
\subtab{(a) Forecasting}
\begin{tabular}{l|ccc|ccc|ccc}
\toprule
& \multicolumn{3}{c|}{\minade@5s$\downarrow$} & \multicolumn{3}{c|}{Cov.$\uparrow$} & \multicolumn{3}{c}{EPA$\uparrow$} \\
Training-time delay & 0\,ms & 100\,ms & 200\,ms & 0\,ms & 100\,ms & 200\,ms & 0\,ms & 100\,ms & 200\,ms \\
\midrule
None           & \textbf{1.417} & 1.510 & 1.634 & \textbf{0.912} & 0.902 & 0.847 & \textbf{0.393} & 0.357 & 0.106 \\
Random, 0--200\,ms & 1.434 & \textbf{1.451} & \textbf{1.456} & 0.907 & \textbf{0.905} & \textbf{0.901} & 0.390 & \textbf{0.385} & \textbf{0.378} \\
\bottomrule
\end{tabular}
\subtab{(b) Detection}
\begin{tabular}{l|ccc|ccc}
\toprule
& \multicolumn{3}{c|}{mAP$_{\mathrm{BEV}}\uparrow$} & \multicolumn{3}{c}{mAP$_{\mathrm{3D}}\uparrow$} \\
Training-time delay & 0\,ms & 100\,ms & 200\,ms & 0\,ms & 100\,ms & 200\,ms \\
\midrule
Random, 0--200\,ms & 0.967 & 0.963 & 0.955 & 0.909 & 0.900 & 0.891 \\
Random, 0--200\,ms + delay-aware fusion & 0.967 & 0.963 & 0.955 & \textbf{0.911} & \textbf{0.902} & 0.891 \\
\bottomrule
\end{tabular}
\end{table}

\FloatBarrier
\section{Implementation details}
\label{app:impl}
\begin{itemize}[leftmargin=*, topsep=2pt, itemsep=2pt, parsep=0pt]
\item \textbf{Perception.} The LiDAR trunk uses a $0.1 \times 0.1 \times 0.2$\,m voxel grid over $[-140.8, 140.8] \times [-40, 40]$\,m, and the TransFusion head~\citep{bai2022transfusion} uses 200 queries of dimension 128. The detector is trained for 30 epochs with a cosine schedule. The cooperative variant uses fused-axial cross-agent attention over three agents within 70\,m (five in the scaling study) and union labels. The camera branch is a Swin-T backbone with depth-supervised lift-splat at $256 \times 512$, trained with the LiDAR trunk frozen and the fuser zero-initialized. The camera-only detector runs at $384 \times 800$ and uses LiDAR depth only as a training label.
\item \textbf{Tracker.} The tracker is trained on 4-frame clips with an existence threshold of 0.3. At deployment, boxes are taken from the detection head at a score threshold of 0.3, matching uses a 2\,m gate, a track is confirmed after 3 detections, and a track is kept for at most 3 frames without a detection.
\item \textbf{Motion head.} The head predicts $K{=}6$ modes of 50 steps at 10\,Hz from a history of 11 positions, with a displacement clamp of 3\,m per step and $k$-means anchors. Lane priors are polylines extracted from the map rasters (skeletonized, 20 points per line; the released converter transposes the two image axes, which we correct). The eight nearest lines within 30\,m are used, with 10\,\% line dropout during training.
\item \textbf{Schedules.} The motion stage is trained for 8 epochs at a learning rate of $2\cdot 10^{-4}$. The joint stage is trained for up to 3 epochs at $10^{-4}$ with a cosine schedule, the multipliers of Section~\ref{sec:training}, and a multiplier of 0.1 for the motion head. The single-agent history cache holds 241,637 entries and covers 86\,\% of the agent-frames with a complete future. The cooperative cache holds 256,840 entries and covers 95\,\%.
\item \textbf{Hardware and software.} Our models are trained on NVIDIA RTX 6000 Ada GPUs with 48\,GB of memory. One iteration of the joint stage takes 0.5\,s for a single agent and 1.4\,s for three agents. The code runs in one Apptainer container with Python 3.10, PyTorch 2.1.1, CUDA 12.1 and MMEngine 0.10.7. The random seed of each run is drawn at launch and recorded in its training log.
\end{itemize}
\end{document}